\documentclass[11pt,a4paper]{article}
\usepackage[margin=1in]{geometry}
\usepackage[T1]{fontenc}
\usepackage{lmodern}
\usepackage{microtype}
\usepackage[round,authoryear]{natbib}
\usepackage[hidelinks]{hyperref}
\hypersetup{
  pdftitle={From Goal Competence to Predictive World Models in POMDPs},
  pdfauthor={Keshav Goyal and Suraj Yadav},
  pdfkeywords={Goal-conditioned reinforcement learning, partial observability, world models}
}
\AtBeginDocument{\lefthyphenmin=2\righthyphenmin=3}
\usepackage{amsmath,amssymb,amsthm}
\usepackage{needspace,placeins}
\usepackage{graphicx,tikz}
\usetikzlibrary{arrows.meta,positioning,calc}
\definecolor{modelblue}{HTML}{2563EB}
\definecolor{modelorange}{HTML}{D97706}
\definecolor{modelgray}{HTML}{94A3B8}

\theoremstyle{plain}
\newtheorem{recoverytheorem}{Theorem}[section]
\theoremstyle{definition}
\newtheorem{definition}[recoverytheorem]{Definition}
\newtheorem{roomexample}[recoverytheorem]{Example}
\theoremstyle{remark}
\newtheorem*{remark}{Remark}

\newcommand{\msg}[1]{\textbf{#1.}\enspace\ignorespaces}
\title{From Goal Competence to Predictive World Models in POMDPs}
\author{%
  Keshav Goyal\textsuperscript{1,}\thanks{Equal contribution.}\qquad
  Suraj Yadav\textsuperscript{2,*,}\thanks{Corresponding author: \href{mailto:suraj-prakash.yadav@uni-tuebingen.de}{\texttt{suraj-prakash.yadav@uni-tuebingen.de}}.}\\[0.6em]
  {\small \textsuperscript{1}Stem Cell Institute, University of Cambridge, United Kingdom}\\
  {\small \textsuperscript{2}Hertie Institute for AI in Brain Health,}\\
  {\small Eberhard-Karls-Universit\"at T\"ubingen, Germany}\\[0.3em]
  {\small \href{mailto:kg603@cam.ac.uk}{\texttt{kg603@cam.ac.uk}},\quad
  \href{mailto:suraj-prakash.yadav@uni-tuebingen.de}{\texttt{suraj-prakash.yadav@uni-tuebingen.de}}}%
}
\date{}

\newcommand{\roomplot}{%
  \begingroup
  \definecolor{roomdark}{HTML}{184E96}%
  \definecolor{roomblue}{HTML}{287EE0}%
  \definecolor{roompale}{HTML}{87B7F0}%
  \definecolor{roomorange}{HTML}{F5772B}%
  \definecolor{roomink}{HTML}{1F2937}%
  \definecolor{roomrule}{HTML}{D9DFE7}%
  \begin{tikzpicture}[x=1pt,y=1pt,
    font=\fontsize{8}{9}\selectfont,
    every node/.style={inner sep=0pt,outer sep=0pt},
    line cap=round,line join=round]
    \path[use as bounding box] (0,0) rectangle (239,118);

    \node[font=\fontsize{8.6}{10}\selectfont\bfseries] at (44,111)
      {(a) The room};
    \node[font=\fontsize{8.6}{10}\selectfont\bfseries] at (180,111)
      {(b) Two forecasts};

    \foreach \xx/\yy/\wallcount/\fillcol in {
      0/2/2/roomdark,1/2/2/roomdark,2/2/1/roomblue,3/2/2/roomdark,
      0/1/1/roomblue,1/1/1/roomblue,2/1/0/roompale,3/1/1/roomblue,
      0/0/2/roomdark,1/0/1/roomblue,2/0/1/roomblue,3/0/2/roomdark}{%
      \fill[\fillcol] ({4+20*\xx},{35+20*\yy}) rectangle
        ({24+20*\xx},{55+20*\yy});
      \ifnum\wallcount=0
        \node[text=roomink,font=\fontsize{9}{10}\selectfont]
          at ({14+20*\xx},{45+20*\yy}) {\wallcount};
      \else
        \node[text=white,font=\fontsize{9}{10}\selectfont]
          at ({14+20*\xx},{45+20*\yy}) {\wallcount};
      \fi
    }
    \foreach \xx in {24,44,64}
      \draw[white,line width=1.1pt] (\xx,35) -- (\xx,95);
    \foreach \yy in {55,75}
      \draw[white,line width=1.1pt] (4,\yy) -- (84,\yy);
    \draw[roomink,line width=1.5pt] (4,35) rectangle (84,95);
    \draw[roomink,line width=1.8pt] (24,75) -- (44,75);

    \filldraw[fill=roomorange,draw=white,line width=.65pt]
      (8.7,39.3) circle[radius=2.8pt];
    \fill[white] (7.9,37.9) -- (10.2,39.3) -- (7.9,40.7) -- cycle;
    \draw[roomorange,line width=1.05pt,-{Stealth[length=3.1pt,width=2.8pt]}]
      (10,33) .. controls (17,27) and (25,27) .. (32,33);
    \node[text=roomorange,font=\fontsize{7.5}{9}\selectfont] at (22,23.5)
      {$0.8$};
    \node[text=roomink,font=\fontsize{7.5}{9}\selectfont] at (10,14)
      {dock};

    \node[text=roomink,font=\fontsize{7.2}{8}\selectfont]
      at (180,99.5) {Probability of reading 1};
    \foreach \yy/\lab in {35/0,63/0.5,91/1}{%
      \draw[roomrule,line width=.35pt] (128,\yy) -- (233,\yy);
      \node[anchor=east,text=roomink,font=\fontsize{7}{8}\selectfont]
        at (124,\yy) {\lab};
    }
    \draw[roomrule,line width=.45pt] (128,35) -- (128,91);
    \fill[roomblue] (143,35) rectangle (163,{35+56*.7175});
    \fill[roomorange] (199,35) rectangle (219,{35+56*.3241});
    \node[font=\fontsize{8}{9}\selectfont,text=roomink]
      at (153,{39+56*.7175}) {$0.7175$};
    \node[font=\fontsize{8}{9}\selectfont,text=roomink]
      at (209,{39+56*.3241}) {$0.3241$};
    \node[anchor=north,font=\fontsize{7.1}{8}\selectfont,text=roomink]
      at (153,29) {From dock};
    \node[anchor=north,font=\fontsize{7.1}{8}\selectfont,text=roomink]
      at (209,29) {Stationary};
    \node[font=\fontsize{7}{8}\selectfont,text=roomink]
      at (180,9) {Reading 2, then move east};
  \end{tikzpicture}%
  \endgroup
}

\usetikzlibrary{plotmarks}
\newcommand{\growthplot}{%
  \begingroup
  \definecolor{growthteal}{HTML}{187783}%
  \definecolor{growthorange}{HTML}{C46A21}%
  \definecolor{growthblue}{HTML}{287EE0}%
  \definecolor{growthgray}{HTML}{5C6675}%
  \definecolor{growthink}{HTML}{1F2937}%
  \definecolor{growthrule}{HTML}{D9DFE7}%
  \definecolor{growthband}{HTML}{E8EDF3}%
  \begin{tikzpicture}[x=1pt,y=1pt,
    font=\fontsize{8}{9}\selectfont,
    every node/.style={inner sep=0pt,outer sep=0pt},
    line cap=round,line join=round]
    \path[use as bounding box] (0,0) rectangle (486,155);
    \node[font=\fontsize{9.2}{11}\selectfont\bfseries] at (126,146)
      {(a) Fixed radius, longer paths};
    \node[font=\fontsize{9.2}{11}\selectfont\bfseries] at (379,146)
      {(b) Examples of distance growth};

    \node[text=growthgray,font=\fontsize{7.5}{9}\selectfont] at (130,132)
      {$R=-2\log(0.9)\simeq0.211$};
    \draw[growthgray,line width=.5pt,densely dotted]
      (130,31) -- (130,125);
    \foreach \nn/\yy in {1/114,2/81,8/48}{%
      \pgfmathsetmacro{\leftend}{34+1600*(1/(1+exp((-2*ln(.9))/\nn))-.44)}%
      \pgfmathsetmacro{\rightend}{34+1600*(1/(1+exp((2*ln(.9))/\nn))-.44)}%
      \draw[growthteal,line width=2pt] (\leftend,\yy) -- (\rightend,\yy);
      \draw[growthteal,line width=.9pt] (\leftend,{\yy-3.5}) -- (\leftend,{\yy+3.5});
      \draw[growthteal,line width=.9pt] (\rightend,{\yy-3.5}) -- (\rightend,{\yy+3.5});
      \node[anchor=east,text=growthink] at (27,\yy) {$n=\nn$};
    }
    \draw[growthink,line width=.55pt] (34,31) -- (226,31);
    \foreach \xx/\lab in {50/0.45,130/0.50,210/0.55}{%
      \draw[growthink,line width=.45pt] (\xx,31) -- (\xx,28);
      \node[anchor=north,text=growthink] at (\xx,24) {$\lab$};
    }
    \node[text=growthink] at (130,6) {Bernoulli parameter $p$};

    \fill[growthband] (278,36) rectangle (474,{36+50*(-2*ln(.9))});
    \foreach \dd in {.5,1,1.5}{%
      \draw[growthrule,line width=.35pt] (278,{36+50*\dd}) -- (474,{36+50*\dd});
    }
    \draw[growthgray,dash pattern=on 2.1pt off 1.8pt,line width=.55pt]
      (278,{36+50*(-2*ln(.9))}) -- (474,{36+50*(-2*ln(.9))});
    \node[anchor=west,text=growthgray,font=\fontsize{7}{8}\selectfont]
      at (477,{36+50*(-2*ln(.9))}) {$R$};
    \draw[growthink,line width=.55pt] (278,126) -- (278,32) -- (474,32);
    \foreach \dd/\lab in {0/0,0.5/0.5,1/1.0,1.5/1.5}{%
      \draw[growthink,line width=.45pt] (278,{36+50*\dd}) -- (275,{36+50*\dd});
      \node[anchor=east,text=growthink] at (271,{36+50*\dd}) {$\lab$};
    }
    \node[text=growthink] at (253,84) {$d_n^\times$};
    \foreach \nn in {1,3,5,7,9}{%
      \draw[growthink,line width=.45pt] ({288+22.5*(\nn-1)},32) -- ({288+22.5*(\nn-1)},29);
      \node[anchor=north,text=growthink] at ({288+22.5*(\nn-1)},24) {$\nn$};
    }
    \node[text=growthink] at (377,6) {Physical actions $n$};

    \begin{scope}[shift={(265.5,36)},x=22.5pt,y=50pt]
      \draw[growthteal,line width=1.2pt,mark=*,mark size=1.8pt]
        plot coordinates {(1,0.105360515658) (2,0.306031211120) (3,0.506701906582) (4,0.707372602044) (5,0.908043297506) (6,1.108713992969) (7,1.309384688431) (8,1.510055383893) (9,1.710726079355)};
      \draw[growthorange,line width=1.15pt,dash pattern=on 4pt off 2pt,mark=triangle*,mark size=2.1pt]
        plot coordinates {(1,0.101158149687) (2,0.226838835551) (3,0.320266410332) (4,0.397089329103) (5,0.479537387674) (6,0.576811596101) (7,0.656493570918) (8,0.740146717300) (9,0.835105320069)};
      \draw[growthblue,line width=1.1pt,dash pattern=on 5pt off 1.4pt on .7pt off 1.4pt,mark=square*,mark size=1.7pt]
        plot coordinates {(1,0.105360515658) (2,0.105360515658) (3,0.105360515658) (4,0.105360515658) (5,0.105360515658) (6,0.105360515658) (7,0.105360515658) (8,0.105360515658) (9,0.105360515658)};
      \draw[growthgray,line width=1pt,densely dotted,mark=diamond*,mark size=2.1pt]
        plot coordinates {(1,0.000000000000) (2,0.000000000000) (3,0.000000000000) (4,0.000000000000) (5,0.000000000000) (6,0.000000000000) (7,0.000000000000) (8,0.000000000000) (9,0.000000000000)};
    \end{scope}

    \draw[growthteal,line width=1.15pt] (287,124) -- (302,124);
    \fill[growthteal] (294.5,124) circle[radius=1.8pt];
    \node[anchor=west,text=growthink,font=\fontsize{7.7}{9}\selectfont]
      at (307,124) {Stationary-law change};
    \draw[growthorange,line width=1.1pt,dash pattern=on 4pt off 2pt] (287,113) -- (302,113);
    \fill[growthorange] (294.5,115.3) -- (292.1,111.4) -- (296.9,111.4) -- cycle;
    \node[anchor=west,text=growthink,font=\fontsize{7.7}{9}\selectfont]
      at (307,113) {Correlated POMDP};
    \draw[growthblue,line width=1.1pt,dash pattern=on 5pt off 1.4pt on .7pt off 1.4pt] (287,102) -- (302,102);
    \fill[growthblue] (292.8,100.3) rectangle (296.2,103.7);
    \node[anchor=west,text=growthink,font=\fontsize{7.7}{9}\selectfont]
      at (307,102) {First-reading change};
    \draw[growthgray,line width=1pt,densely dotted] (287,91) -- (302,91);
    \fill[growthgray] (294.5,93.3) -- (292.5,91) -- (294.5,88.7) -- (296.5,91) -- cycle;
    \node[anchor=west,text=growthink,font=\fontsize{7.7}{9}\selectfont]
      at (307,91) {Invisible change};
  \end{tikzpicture}%
  \endgroup
}

\begin{document}
\maketitle

\begin{abstract}
What predictive information does competence across many goals reveal about a partially observed environment? We study finite communicating partially observable Markov decision processes, using only the first actions of a deterministic goal-conditioned policy. Our approach pulls back a distance on observable path distributions to the space of environments. With strictly positive emissions, this geometry characterizes exactly when two environments admit competent agents whose first actions agree on every finite observable goal. Under the same assumption, relative regret $\delta<1$ on every such goal yields next-observation estimates after any fixed history and action with asymptotic total variation error at most $\delta/(2-\delta)$. The first actions also determine the exact stationary observation--action law under independent, full-support exploration, without requiring positive emissions or resets. Conditioning this law on histories from the actual start yields predictions of future trajectories that become accurate almost surely, uniformly over policies and finite horizons, provided exploration keeps every action's probability bounded away from zero. These results extend world-model extraction beyond full observability and distinguish observable prediction from identification of hidden dynamics.
\end{abstract}

\section{Introduction}
\label{sec:introduction}

Goal-conditioned reinforcement learning trains a single policy to pursue different goals supplied as inputs \citep{kaelbling1993learning,schaul2015universal,liu2022goal}.
Here, goals can specify sequences of conditions on observations and actions: a household robot might need to find an object, pass through a doorway, and return to its charging station.
Model-based reinforcement learning uses explicit predictions to guide policy learning \citep{hafner2025mastering}, while goal-conditioned policies can also be learned directly from experience \citep{andrychowicz2017hindsight,ghosh2021learning,eysenbach2022contrastive}.
What predictive information, then, must a policy contain to act competently across a broad range of goals?

\citet{richens2025general} show that, in a finite communicating Markov decision process (MDP) with fully observed states, a sufficiently competent goal-conditioned policy already contains a predictive world model. Specifically, the policy's choices determine the transition probabilities $T_a(s,s')$. To estimate $T_a(s,s')$ they construct goals that require $n$ trials, each beginning with a visit to $s$ followed by action $a$. The agent's first action commits it to one of two branches. One succeeds if at most $r$ trials end in $s'$, the other if more than $r$ do. By varying $r$ and observing these choices, they recover $T_a(s,s')$ with increasing accuracy as $n$ grows.

In many of the settings that motivate goal-conditioned learning, the agent does not observe the Markov state \citep{ni2022recurrent}. A robot has noisy range readings or images and must infer its pose and surroundings \citep{fox1998active}. In dialogue \citep{young2013pomdp} or imperfect-information games, relevant aspects of the state may be inaccessible altogether. This leads to the following natural question: In a partially observable MDP (POMDP), can we use a competent agent's choices on goals defined over observation and action sequences to recover the next-observation law after a given history and action?
The proof of \citet{richens2025general} relies on returning to the same state to repeat a trial with the same transition probability.
In a POMDP, two histories ending in the same observation can give different next-observation laws under the same action, so returning to that observation need not reproduce the trial.  
This difficulty motivates a geometric reformulation. We compare environments through the conditional distributions they induce on observable paths and ask how far apart these distributions can be while the same first actions remain competent in both. Pullback constructions transfer geometric structures along maps and are
standard in differential and algebraic geometry
\citep{lee2018riemannian,hartshorne1977algebraic}.
Recent machine-learning applications of pullback metrics include generative
latent spaces \citep{arvanitidis2022pulling}, learned data manifolds
\citep{diepeveen2025score}, and comparisons between neural representations
\citep{yu2025connecting}. Here we pull back a distance on observable path
distributions to the space of environments: two environments are close
when their induced path laws are close.
Consider a goal that, given an initial observation, offers two paths beginning with different actions. If their probabilities under the prescribed actions are $p$ and $q$, either first action is admissible when $|\log(p/q)|\leq\ell_\delta$, where $\ell_\delta=-\log(1-\delta)$. Let $\Phi_{n,y}(M)$ be the conditional distribution of the next $n$
action--observation pairs in $M$, given the initial observation $y$, under
a fixed independent full-support exploration law. The pullback distance
\[
 d_n^\times(M,N)
 =\max_y D^\times\!\bigl(\Phi_{n,y}(M),\Phi_{n,y}(N)\bigr)
\]
measures the largest change between the two models in the log ratio of
probabilities of paths beginning with different actions. The maximum is
over their common feasible initial observations. We prove that two
POMDPs with strictly positive sensors can admit $\delta$-competent agents
whose first actions agree for every finite observable goal and feasible
initial observation exactly when
\[
 \sup_{n\ge1}d_n^\times(M,N)\le 2\ell_\delta.
\]

\msg{Main contributions}
Our main contribution is theoretical and conceptual: we determine what
observable predictive information goal competence entails when states
are hidden. This addresses the partial-observability limitation identified
by \citet[Section~4]{richens2025general}.
\citet[Sections~4.2 and~5]{cifuentes2026general} extends transition recovery to
POMDPs using goals expressed in hidden states, while leaving recovery
from observation-defined goals open; we study this observable-goal setting.
We characterize first-action compatibility through the pullback geometry
of observable path laws (Theorem~\ref{thm:comparison}). Under positive
emissions, Theorem~\ref{thm:recovery} estimates the next-observation
distribution after any fixed feasible history and action with asymptotic
total variation error at most $\delta/(2-\delta)$.
Theorem~\ref{thm:exploration} recovers the exact stationary observable
law and asymptotically accurate forecasts under persistent exploration,
uniformly over future policies and finite horizons, for any finite
communicating POMDP.
The prediction results require competence only on explicit, restricted
goal families and do not assume a reset action. They identify predictive
information recoverable from behavior, without requiring a particular
agent architecture or a uniquely identifiable hidden-state model.
Working with observable path measures also separates the geometry from
a finite latent parametrization, providing a route to continuous-space
extensions (Section~\ref{sec:limitations}).

\section{Setup and main result}\label{sec:main}
\begin{definition}[Finite POMDP]\label{def:pomdp}
Let $S,A,O$ be finite sets of hidden states, actions and observations. A POMDP $M=(S,A,O,T,E,b)$ has initial belief state $b$, transition matrices $T_a$ and emission matrix $E$. After action $a$ in state $s$, the next state has the distribution $T_a(s,\cdot)$. At every time $t$, state $S_t$ emits $O_t\sim E(S_t,\cdot)$. We assume $|A|,|O|\geq2$. The process is \emph{communicating} if every state can reach every other with positive probability under some action sequence. 
\end{definition}

Throughout, the POMDP is finite and communicating. Additional positivity
assumptions are stated where required.

The observable history $H_t=(O_0,A_1,O_1,\ldots,A_t,O_t)$ takes values in $\mathcal H_t=O\times(A\times O)^t$. A history $h$ is feasible if its observations have positive probability from $b$ under its listed actions.
\begin{definition}[Predictive world model]\label{def:predictor}
For each feasible history $h\in\mathcal H_t$ and action $a$, the probability of observing $o$ is
\[
 K_t(h,a)(o)=\Pr(O_{t+1}=o\mid H_t=h, A_{t+1}=a).
\]
The family $(K_t)_{t\geq0}$ is the predictive world model.
A policy specifies an action distribution $\pi(\cdot\mid h)\in\Delta(A)$ at each history $h$, where $\Delta(X)$ denotes the set of probability distributions on $X$.
Together, $K$ and $\pi$ determine the distribution $P_h^{\pi,k}$ of the next $k$ action--observation pairs after $h$. For probability distributions $P,Q$ on a finite set $X$, let
$\operatorname{TV}(P,Q)=\frac12\sum_{x\in X}|P(x)-Q(x)|$.

\end{definition}
\Needspace{9\baselineskip}
\begin{definition}[Goals and competence]\label{def:competence}
An observable goal of horizon $m$ is a set $G\subseteq\mathcal H_m$, achieved when $H_m\in G$.
A deterministic goal-conditioned agent assigns a deterministic policy $\pi_G$ to each goal.
For $0\leq\delta<1$, the agent is \emph{$\delta$-competent} if, for every finite goal $G$,
\[
  \Pr\nolimits_M^{\pi_G}(H_m \in G)
  \geq (1-\delta)\max_\pi \Pr\nolimits_M^\pi(H_m \in G).
\]

\end{definition}
\begin{remark}
Competence concerns the probability of achieving the entire goal.
To extract observable predictions, we specify a goal $G$ and a feasible
initial observation $y$ and record only the action the agent would take
first. We may restrict $G$ to histories beginning with $y$; the probability
of that initial observation then cancels from the competence inequality.
Varying $G$ while keeping $y$ fixed lets us compare the agent's choices
without observing the entire trajectory or its outcome.
\end{remark}
\begin{recoverytheorem}[Extraction of observable predictive kernels]\label{thm:recovery}
Suppose the emission matrix of $M$ has strictly positive entries.
Let $\pi$ be a deterministic goal-conditioned agent with relative regret
at most $\delta<1$ on every finite observable goal. Its first actions
on goals of at most $n$ actions yield estimates $\widehat K_{t,n}(h,a)$
such that, for every $t\ge0$, feasible $h\in\mathcal H_t$, and $a\in A$,
\[
 \limsup_{n\to\infty}
 \operatorname{TV}\!\bigl(\widehat K_{t,n}(h,a),K_t(h,a)\bigr)
 \le \frac{\delta}{2-\delta}.
\]
\end{recoverytheorem}
The preceding bound concerns a fixed history and can remain positive at nonzero regret. Along exploration, a predictor extracted from the same agent becomes accurate, even when some emission probabilities are zero.

\begin{recoverytheorem}[Prediction after exploration]\label{thm:exploration}
Let $M$ be a finite communicating POMDP, and let $\pi$ be a deterministic
goal-conditioned agent with relative regret at most $\delta<1$ on every
finite observable goal. Its first actions determine a predictive world
model $\overline K$ with the following guarantee. Suppose exploration
starts from the actual initial distribution $b$ and assigns each action
conditional probability at least $\epsilon>0$ at every step. Then,
with probability one, for every action $a$,
\[
 \operatorname{TV}\!\bigl(\overline K_t(H_t,a),K_t(H_t,a)\bigr)
 \longrightarrow 0 \qquad (t\to\infty).
\]
The same convergence holds for the distributions of future
action--observation sequences, uniformly over all future policies and
finite horizons.
\end{recoverytheorem}

\begin{remark}[Competence on fewer goals]
Competence on every finite goal is a substantial assumption. Each
theorem, however, remains valid when the competence inequality is
required only on a smaller family chosen independently of the
environment. Theorem~\ref{thm:recovery} needs only goals that compare
a prescribed action--observation record against a reference lottery
built from parity tests on observations. Theorem~\ref{thm:exploration}
needs only goals that compare opposite threshold claims about the
frequency of an observation--action block along prescribed actions.
In each case, the first action selects one of two alternatives.

Appendices~\ref{app:forecast-proof} and~\ref{app:exploration-proof}
define these families and prove the corresponding results under
restricted competence. For fixed $A,O$, each family contains at most
$\exp(O(n))$ goals through horizon $n$, whereas all subsets of
$\mathcal H_n$ number $2^{|O|(|A||O|)^n}$. This reduction still
requires unbounded horizons; it does not provide a fixed finite
goal bank or an efficient extraction algorithm. It concerns the two
prediction theorems; the compatibility theorem in Section~\ref{sec:geometry}
retains its all-goal formulation.
\end{remark}

\msg{Fully observed specialization}
In a communicating MDP, $K_t(h,a)=T_a(s_t,\cdot)$.
The stationary observation--action law determines every transition row,
giving exact recovery at fixed $\delta<1$, as in
\citet[Theorem~1]{richens2025general}.

\FloatBarrier
\begin{figure}[!htb]
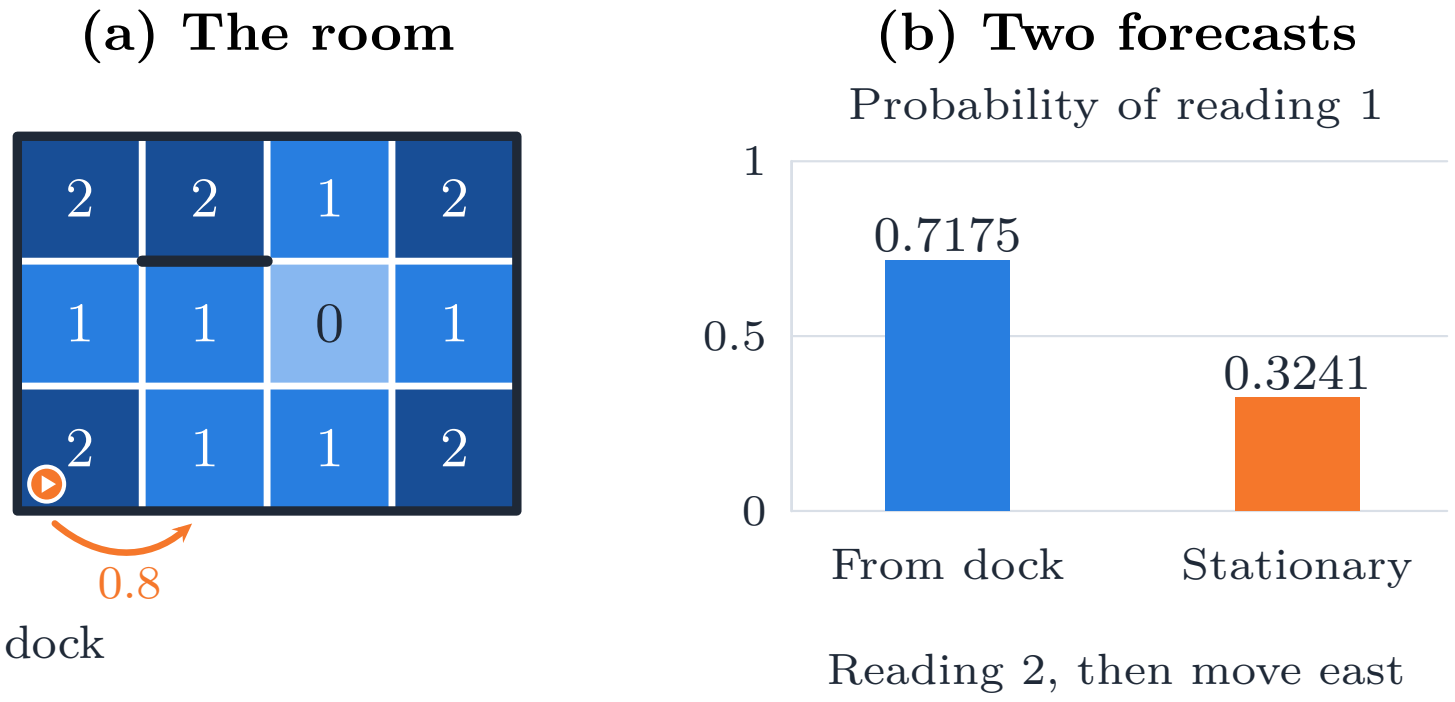

  \centering
  \resizebox{.62\textwidth}{!}{\roomplot}
  \caption{\textbf{The room and its two forecasts.} (a) Cells are labelled and coloured by their wall count. The robot starts at the dock; an unblocked move succeeds with probability $.8$. (b) Both forecasts condition on reading~2 and moving east. The probability of reading~1 is $.7175$ from the dock and $.3241$ at stationarity under uniform exploration.}
  \label{fig:room}
\end{figure}

\begin{roomexample}[Robot in a room]\label{ex:room}
The twelve cells in Figure~\ref{fig:room} are the hidden states and $b$ puts unit mass at the dock. A compass move succeeds with probability $.8$ unless blocked. Otherwise the robot stays put. The sensor copies the wall count with probability $.85$ and otherwise draws uniformly from $\{0,1,2,3\}$. The correct label thus has probability $.8875$ and each error $.0375$. With two walls at the dock and one at its eastern neighbour, $K_0((2),\mathrm{east})(1)=.8(.8875)+.2(.0375)=.7175$. Under uniform exploration, the stationary cell distribution is uniform, and the same conditional forecast is $.3241$.

Let $G=\{(2,\mathrm{east},1),(2,\mathrm{west},2)\}$. Both branches require $O_0=2$. West is blocked, so another~2 has probability $.8875$. Since $.7175<.9(.8875)$, a $0.1$-competent agent must choose west first
for this goal when its initial reading is $2$.

\end{roomexample}

\FloatBarrier

\section{Pullback geometry on model space}\label{sec:geometry}
The robot chose west in Example~\ref{ex:room}. A candidate room explains that answer if west can achieve the required fraction of its optimal success probability. Each additional goal imposes another such constraint. To prove Theorem~\ref{thm:recovery}, we ask which predictions can still vary among models satisfying all of them.

\begin{definition}[Compatibility with an agent's choices]\label{def:compatibility}
Fix a deterministic goal-conditioned agent $\pi$ and a class $\mathcal M$
of environments with common action and observation alphabets and the
same set $Y\subseteq O$ of feasible initial observations. A model
$N\in\mathcal M$ is compatible with $\pi$ through $n$ actions if it admits
a deterministic goal-conditioned agent that satisfies the competence
inequality with regret $\delta$ for every goal of at most $n$ actions and
chooses the same first action as $\pi$ for each such goal and every
$y\in Y$. Denote this set of models by $\mathcal I_{n,\delta}(\pi)$.
The agents' later actions may differ.
\end{definition}
\begin{figure}[!htb]
  \centering
  \resizebox{.62\textwidth}{!}{%
  \begin{tikzpicture}[x=1cm,y=1cm,font=\small,line width=.65pt]
    \draw[dashed,draw=modelgray,fill=modelblue!2] (0,0) ellipse (2.48 and 1.42);
    \draw[modelblue!50,fill=modelblue!6] (-.13,-.10) ellipse (1.98 and 1.04);
    \draw[modelblue!70,fill=modelblue!12] (-.38,-.18) ellipse (1.32 and .67);
    \draw[modelblue,fill=modelblue!22] (-.56,-.19) ellipse (.60 and .32);
    \fill[modelblue] (-.66,-.20) circle (2.2pt);
    \node[right=1pt] at (-.66,-.20) {$M$};
    \draw[modelgray] (1.10,1.27) -- (2.20,1.42) -- (2.52,1.42);
    \node[anchor=west] at (2.52,1.42) {$\mathcal M$};
    \draw[modelgray] (1.44,.53) -- (2.25,.76) -- (2.52,.76);
    \node[anchor=west] at (2.52,.76) {$\mathcal I_{1,\delta}(\pi)$};
    \draw[modelgray] (.94,-.20) -- (2.25,.08) -- (2.52,.08);
    \node[anchor=west] at (2.52,.08) {$\mathcal I_{2,\delta}(\pi)$};
    \draw[modelgray] (0,-.30) -- (1.92,-.61) -- (2.52,-.61);
    \node[anchor=west] at (2.52,-.61) {$\mathcal I_{n,\delta}(\pi)$};
  \end{tikzpicture}}
  \caption{Models compatible with one agent's first actions as the maximum goal horizon increases. The true model $M$ belongs to every set. The contours illustrate inclusion; the intersection may contain several latent models.}
  \label{fig:nested_compatibility}
\end{figure}
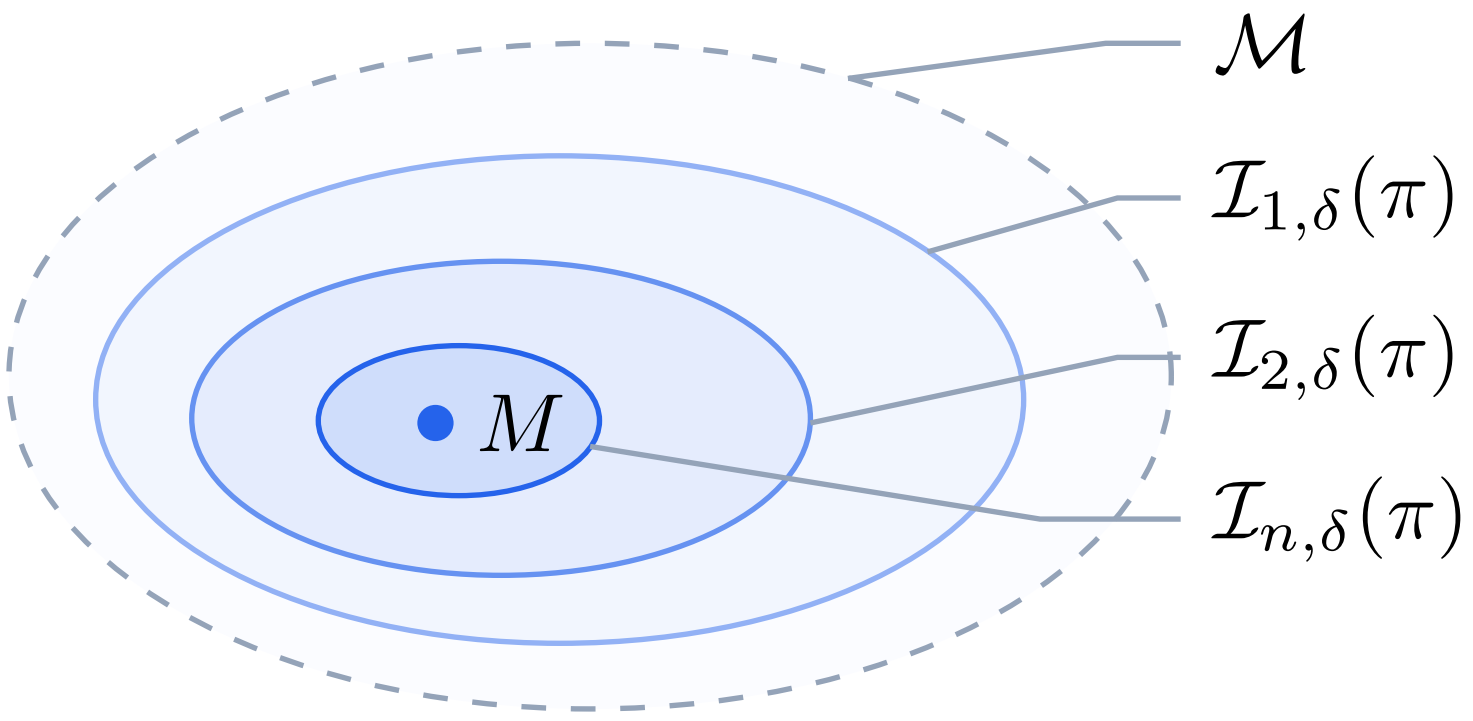

Increasing the maximum goal horizon adds constraints, so
\[
 \mathcal I_{1,\delta}(\pi)\supseteq
 \mathcal I_{2,\delta}(\pi)\supseteq\cdots\supseteq
 \mathcal I_{n,\delta}(\pi).
\]
If $\pi$ is $\delta$-competent in the true model $M$, then $M$ belongs
to every set. Figure~\ref{fig:nested_compatibility} illustrates these successive constraints from
one agent. We next compare two models directly and ask when competent
agents in them can give agreeing first actions.

\msg{Conditional path laws}
Choose actions independently from a known distribution $\lambda$ with
$\lambda(a)>0$ for every $a\in A$. For
$w=(a_1,o_1,\ldots,a_n,o_n)$, write $a_1(w)$ for its first action.
Its probability conditional on $O_0=y$ equals
$\prod_{i=1}^n\lambda(a_i)$ times the probability of its observations
under the prescribed actions. Define
\begin{equation}\label{eq:path-map}
 \begin{aligned}
   \Phi_{n,y}:\mathcal M&\longrightarrow \mathcal P_n=\Delta((A\times O)^n),\\
   \Phi_{n,y}(M)(w)&=\Pr_M^\lambda(w\mid O_0=y).
 \end{aligned}
\end{equation}
For the distance calculations below, restrict $\mathcal M$ to models
with strictly positive conditional path laws. A strictly positive
emission matrix is sufficient, even when transition probabilities can
be zero.
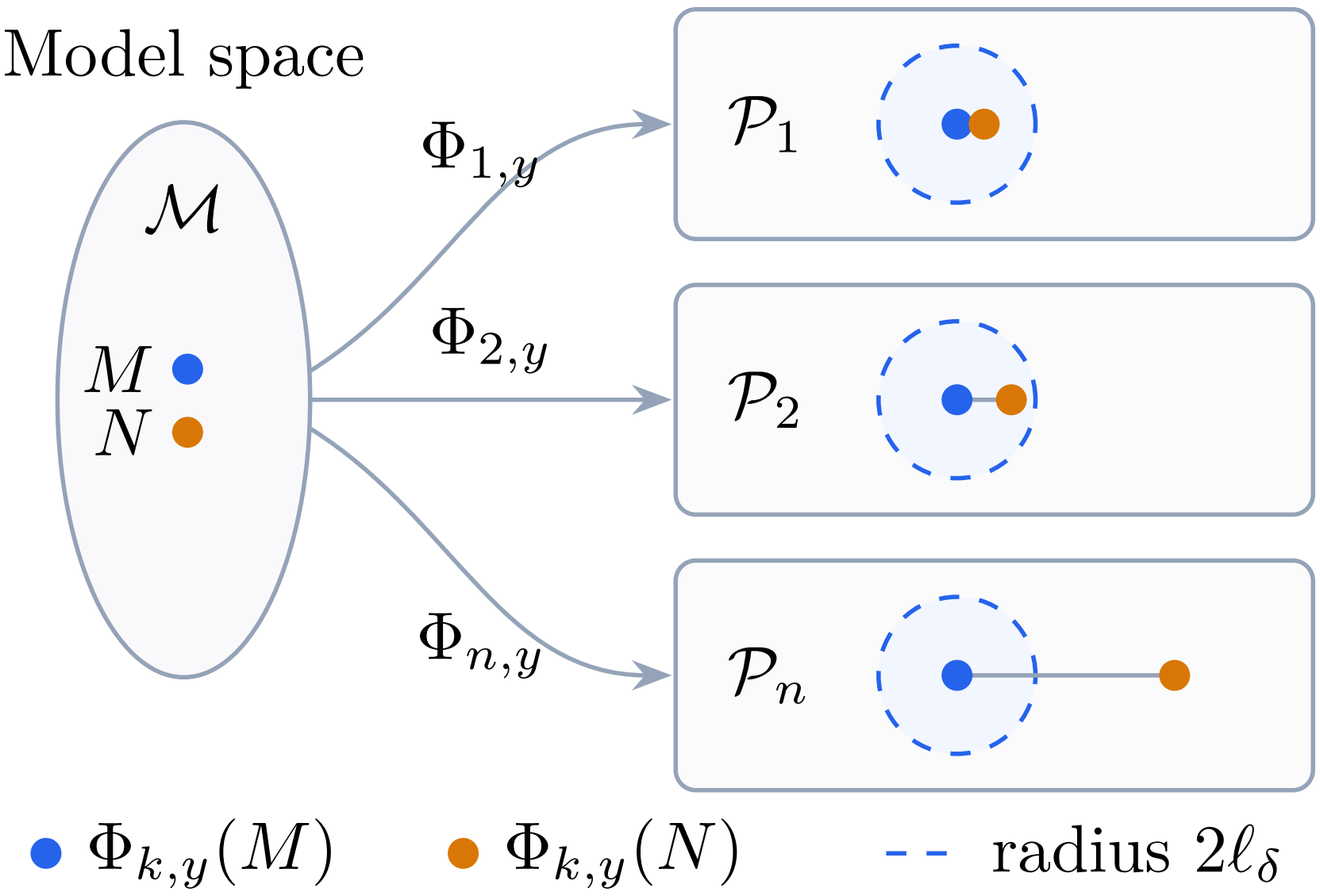
\begin{figure}[!htb]
  \centering
  \resizebox{.70\textwidth}{!}{%
  \begin{tikzpicture}[x=1cm,y=1cm,font=\small,>=Stealth,line width=.65pt]
    \node at (0,1.78) {Model space};
    \draw[draw=modelgray,fill=modelgray!6] (0,0) ellipse (.66 and 1.45);
    \node at (0,1.00) {$\mathcal M$};
    \fill[modelblue] (.02,.16) circle (2.3pt);
    \node[left=1pt] at (.02,.16) {$M$};
    \fill[modelorange] (.02,-.17) circle (2.3pt);
    \node[left=1pt] at (.02,-.17) {$N$};
    \foreach \h/\k/\offset in {1.44/1/.142,0/2/.284,-1.44/n/1.137}{
      \begin{scope}[yshift=\h cm]
        \draw[rounded corners=3pt,draw=modelgray,fill=modelgray!4]
             (2.57,-.60) rectangle (5.90,.60);
        \node[anchor=west] at (2.70,0) {$\mathcal P_{\k}$};
        \draw[dashed,modelblue,fill=modelblue!6] (4.04,0) circle (.41);
        \draw[modelgray] (4.04,0) -- ({4.04+\offset},0);
        \fill[modelblue] (4.04,0) circle (2.3pt);
        \fill[modelorange] ({4.04+\offset},0) circle (2.3pt);
      \end{scope}
    }
    \draw[->,modelgray] (.66,.15) to[out=32,in=180]
        node[pos=.50,above,text=black] {$\Phi_{1,y}$} (2.55,1.44);
    \draw[->,modelgray] (.66,0) -- node[midway,above,text=black]
        {$\Phi_{2,y}$} (2.55,0);
    \draw[->,modelgray] (.66,-.15) to[out=-32,in=180]
        node[pos=.50,below,text=black] {$\Phi_{n,y}$} (2.55,-1.44);
    \fill[modelblue] (-.72,-2.37) circle (2.3pt);
    \node[anchor=west] at (-.65,-2.37) {$\Phi_{k,y}(M)$};
    \fill[modelorange] (1.46,-2.37) circle (2.3pt);
    \node[anchor=west] at (1.53,-2.37) {$\Phi_{k,y}(N)$};
    \draw[dashed,modelblue] (3.67,-2.37) -- (4.04,-2.37);
    \node[anchor=west] at (4.08,-2.37) {radius $2\ell_\delta$};
  \end{tikzpicture}}
  \caption{Two rooms with sensor accuracies $.8875$ and $.88$, conditional on the dock reading $y=2$. At horizons $1,2,n=8$ their distances are $.073,.146,.584$. The dashed circle represents the same tolerance $2\ell_{.1}\simeq .211$ in each path space.}
  \label{fig:path_space_expansion}
\end{figure}
\Needspace{3\baselineskip}
\msg{The distance seen by a first action}
Fix $y\in Y$ and two length-$n$ records $w,v$ with
$a_1(w)\ne a_1(v)$. Consider the goal
$G=\{(y,w),(y,v)\}$.
Let $p,q$ be the probabilities of the observations in $w,v$ under their
respective prescribed actions, conditional on $O_0=y$.
The first action commits the agent to one record, so the maximum
conditional success probabilities of the two branches are $p$ and $q$.
Both first actions are admissible at relative regret $\delta$ exactly when
\[
 \min(p,q)\ge(1-\delta)\max(p,q),
\]
or equivalently $|\log(p/q)|\le\ell_\delta$, where
$\ell_\delta=-\log(1-\delta)$.
We therefore compare environments through the change in this log ratio.
For strictly positive $P,Q\in\mathcal P_n$, set
$r_{P,Q}(w)=\log(P(w)/Q(w))$ and define
\[
 D^\times(P,Q)=
 \max_{a_1(w)\ne a_1(v)}
 |r_{P,Q}(w)-r_{P,Q}(v)|.
\]
Without the restriction on first actions, the maximum is Hilbert's
projective metric. The restriction records which pairs of paths can be
compared by a single first action. Pulling back $D^\times$ gives
\begin{equation}\label{eq:pullback}
 d_n^\times(M,N)=
 \max_{y\in Y}
 D^\times\!\bigl(\Phi_{n,y}(M),\Phi_{n,y}(N)\bigr).
\end{equation}
The action factors $\prod_i\lambda(a_i)$ cancel from each likelihood
ratio, so $d_n^\times$ is independent of the chosen full-support
exploration distribution. It is a pseudometric on environments:
distinct hidden realizations can induce identical conditional path laws.

Marginalizing the last action--observation pair in $\Phi_{n+1,y}$ gives
$\Phi_{n,y}$. Each prefix likelihood ratio is therefore a weighted
average of the ratios of its extensions, all of which have the same
first action. Consequently,
$d_n^\times(M,N)\le d_{n+1}^\times(M,N)$.
For a fixed model $M$ and radius $R$, the corresponding closed ball is
\[
 \bigcap_{y\in Y}
 \Phi_{n,y}^{-1}\!\left(
 B_{D^\times}\bigl(\Phi_{n,y}(M),R\bigr)\right),
\]
where $B_{D^\times}(P,R)$ is the closed radius-$R$ ball around $P$.
These sets are nested as $n$ increases. Figure~\ref{fig:path_space_expansion} illustrates one factor
of this intersection at $R=2\ell_\delta$.

\begin{figure}[!t]
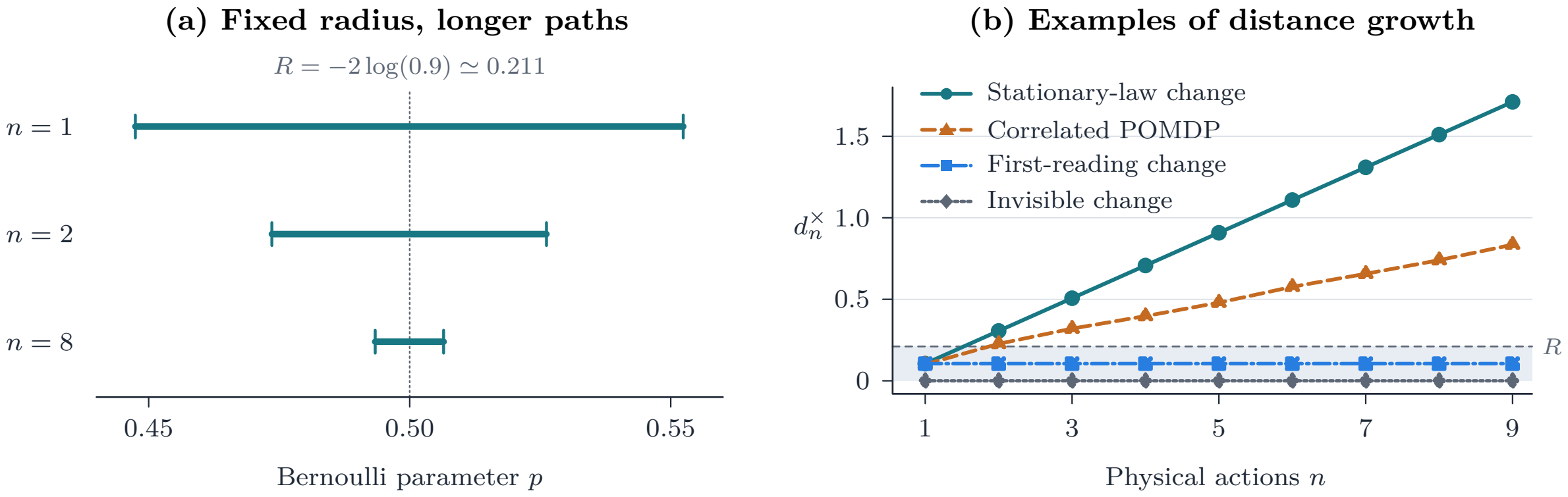

  \centering
  \resizebox{\textwidth}{!}{\growthplot}
  \caption{\textbf{Pullback resolution and examples of distance growth.}
  \textbf{(a)} Independent Bernoulli readings under either of two equivalent
  actions. Each interval is the inverse image of the same radius
  $R=2\ell_{.1}\simeq.2107$ around $p=1/2$.
  \textbf{(b)} Three changes to a positive four-state POMDP, together with a
  correlated two-state pair. The first-reading curve is
  $\log(10/9)\simeq.1054$ at every horizon; the invisible change gives zero.
  Shading marks $[0,R]$. Crossing $R$ can require additional calibration
  actions before different choices are forced.
  Appendix~\ref{app:distance-examples} specifies the models and computation.}
  \label{fig:radius-growth}
\end{figure}

\begin{recoverytheorem}[Agreement of first actions]\label{thm:comparison}
Let $M,N$ have common feasible initial observations. Suppose every next
observation has conditional probability at least $\kappa>0$ after every
feasible history and action in either model. Write $R=2\ell_\delta$.
\begin{enumerate}
\item[(i)] If $d_n^\times(M,N)\le R$, the models admit agents that
satisfy the competence inequality with regret $\delta$ for every goal
of at most $n$ actions and choose the same first action for each such
goal and feasible initial observation.
\item[(ii)] There are constants $0<\alpha<1$ and $c,C>0$, depending
only on $\kappa$, such that, for every sufficiently large $n$ and every
deterministic goal-conditioned agent $\pi$,
\begin{gather*}
 M,N\in\mathcal I_{n,\delta}(\pi)\\
 \Longrightarrow\quad
 d_{\lfloor\alpha n\rfloor}^\times(M,N)\le R+Ce^{-cn}.
\end{gather*}
\end{enumerate}
\end{recoverytheorem}
Part (ii) bounds the diameter of the models compatible with one agent
at a shorter path horizon. Part (i) guarantees that agreeing first
actions are possible; it does not guarantee agreement with the
particular agent being queried. For example, revisit the east--west
goal in Example~\ref{ex:room} with correct-reading probability $q$ and three
equiprobable errors. The east and west branches have probabilities
$(11q+1)/15$ and $q$. At $10\%$ regret, east is admissible at $q=.39$
but not at $q=.41$. The two rooms satisfy
$d_1^\times\simeq .083<.211$ and can admit competent agents with
agreeing first actions, yet an observed east reply rules out the
second room.

The proof is given in Appendix~\ref{app:comparison-proof}.

At unbounded horizon the calibration cost disappears. Under the same
positivity assumption, the two models admit $\delta$-competent agents
whose first actions agree for every finite goal and feasible initial
observation exactly when
\[
 \sup_{n\ge1}d_n^\times(M,N)\le2\ell_\delta.
\]
A strictly positive sensor supplies the required lower bound in a
finite POMDP.

\msg{What longer paths reveal}
Figure~\ref{fig:radius-growth} illustrates how the fixed radius is
pulled back to model space. For a family $M_p$ with equivalent actions
and independent Bernoulli($p$) readings,
\[
 d_n^\times(M_p,M_{1/2})
 =n\left|\log\frac{p}{1-p}\right|.
\]
The intervals in panel (a) therefore shrink asymptotically as $1/n$.
Panel (b) shows why longer paths need not amplify every model difference.
In these examples, a change to the stationary observable law gives a
growing distance, a change confined to the first post-action reading
stays within the $10\%$-regret radius at every horizon, and an invisible
change in the hidden dynamics has distance zero. 

\section{Strategy of the proof}
\label{sec:strategy}

Fix an action distribution $\lambda$ with $\lambda(a)>0$ for every
$a\in A$, and choose reference actions independently according to
$\lambda$. Communication makes
$T_\lambda=\sum_a\lambda(a)T_a$ irreducible, with unique stationary
distribution $\sigma$. Write $\nu_u^\lambda$ for the observable path
law with initial distribution $u$. We first prove
Theorem~\ref{thm:exploration} in three steps, then explain the
fixed-history bound in Theorem~\ref{thm:recovery}.

Section~\ref{sec:geometry} quantifies compatibility by pulling a
fixed log-ratio tolerance back to model space. Below, count-threshold
goals identify a single stationary observable law, although several
hidden models may realize it. The fixed-history argument bounds the
projective distance between the true forecast and each limiting
estimate. Full proofs are in
Appendices~\ref{app:forecast-proof} and~\ref{app:exploration-proof}.

\msg{Step 1. Start at $\sigma$ and follow $\lambda$}
The target in this reference case is the stationary law
$\nu_\sigma^\lambda$. To identify it, use goals whose first actions
commit to opposite threshold claims about the frequency of a finite
observation--action block. Under $\lambda$, these frequencies converge
to their stationary probabilities from every initial distribution,
even when the dynamics are periodic. If two models assign different
probabilities to a block, averaging over action lists sampled from
$\lambda$ supplies a fixed list that, at any fixed $\delta<1$, forces
opposite first actions when it is sufficiently long. Thus the agent's choices determine
$\nu_\sigma^\lambda$, including when the agent starts from $b$.
Its conditional predictions are
\[
 K_t^\sigma(h,a)(o)
 =\frac{\nu_\sigma^\lambda(hao)}
        {\nu_\sigma^\lambda(h)\lambda(a)},
\]
where $hao$ appends action $a$ and observation $o$ to $h$.
For the process started at $\sigma$, these predictions are exact.

\msg{Step 2. Start at $b$ and still follow $\lambda$}
Now change only the initial distribution to the POMDP's actual start
$b$. Since $\sigma$ assigns positive probability to every hidden state,
\[
 \nu_b^\lambda\ll\nu_\sigma^\lambda.
\]
The merging theorem of \citet{blackwell1962merging} implies that their
conditional laws of future exploration events approach one another
in total variation, almost surely along histories generated from $b$.
Both laws condition on the same realized history. Thus the predictions
from Step~1 become accurate for continued $\lambda$-exploration from
the actual start.

\msg{Step 3. Pass to arbitrary future policies}
Positive action probabilities let us divide the exploration factors
out of each fixed prescribed test, preserving convergence of its
predicted probability. Test probabilities, viewed as vectors indexed
by the hidden state, span a finite-dimensional space. The success
vectors of all future policy--goal pairs lie in its intersection with
$[0,1]^{|S|}$. Their bounded coordinates in a fixed basis turn
convergence on finitely many tests into uniform convergence over
future policies and finite horizons. For history-dependent
exploration with every action probability at least $\epsilon>0$,
apply the same domination and merging argument under that exploration
rule; its action factors again cancel on a fixed history and are
bounded below on each basis test. Taking $\overline K=K^\sigma$ proves
Theorem~\ref{thm:exploration}. This uses the exact stationary law
identified from choices on count-threshold goals.

\msg{The fixed-history bound}
Theorem~\ref{thm:recovery} uses a separate calibration argument.
With positive emissions, parity tests over long prescribed blocks
produce nearly fair bits, and hence reference lotteries. Comparing
record events against these lotteries gives scores asymptotically
between $\gamma p$ and $p/\gamma$, where $p$ is the probability of the
record's observations, conditional on its initial reading and under its
prescribed actions, and $\gamma=1-\delta$. Normalizing the scores for the extensions
$(h,a,o)$ over $o$ cancels the common prefix probability. The resulting
likelihood ratios vary asymptotically by at most a factor $\gamma^{-2}$:
every limiting forecast is within Hilbert projective distance
$2\ell_\delta$ of the true forecast. The projective-to-total-variation
inequality then gives $(1-\gamma)/(1+\gamma)=\delta/(2-\delta)$.

\section{Experiments: prediction from first actions}
\label{sec:experiments}

We study two finite communicating POMDPs, \emph{Concert} and
\emph{Shuttle}, from the benchmark repository of
\citet{cassandraPomdpExamples}.
Concert tests prediction after a specified observation history;
Shuttle tests recovery of stationary observable probabilities when
emissions may be zero.

\subsection{The two benchmark POMDPs}
\label{sec:experiment-benchmarks}

We use the notation of Definition~\ref{def:pomdp}, with matrix rows
and columns ordered as specified below.
Shuttle uses the action-independent matrix $E(s,o)$ of Section~\ref{sec:main}.
Concert's benchmark sensor also depends on the preceding action:
\[
 E_a(s',o)=\Pr(O_{t+1}=o\mid S_{t+1}=s',A_{t+1}=a).
\]
We explicitly retain this convention and write $E_{\mathrm{init}}$
for the sensor producing $O_0$ from $S_0\sim b$.
Appendix~\ref{app:experiment-sensors} explains why the record
construction extends to these action-dependent sensors.

\begin{table}[!t]
\centering
\caption{\textbf{Shuttle transition and emission matrices.}
The rows and columns of each $T_a$ are ordered $s_0,\ldots,s_7$.
The rows of $E$ use the same state order; its columns are
$o_0,\ldots,o_4$, as defined in Section~\ref{sec:experiment-benchmarks}.
Transition entries are $T_a(s,s')$ and emission entries are $E(s,o)$.
The sensor is action-independent, and the initial state is $s_7$.}
\label{tab:shuttle-matrices}
\begingroup
\footnotesize
\setlength{\arraycolsep}{2.3pt}
\renewcommand{\arraystretch}{1.05}
\begin{minipage}[t]{0.32\textwidth}\centering
$T_{\mathrm{turn}}$
\[
\begin{pmatrix}
0 & 1 & 0 & 0 & 0 & 0 & 0 & 0 \\
0 & 0 & 0 & 0 & 1 & 0 & 0 & 0 \\
0 & 0 & 0 & 0 & 0 & 1 & 0 & 0 \\
0 & 0 & 0 & 0 & 0 & 0 & 1 & 0 \\
0 & 1 & 0 & 0 & 0 & 0 & 0 & 0 \\
0 & 0 & 1 & 0 & 0 & 0 & 0 & 0 \\
0 & 0 & 0 & 1 & 0 & 0 & 0 & 0 \\
0 & 1 & 0 & 0 & 0 & 0 & 0 & 0
\end{pmatrix}
\]
\end{minipage}\hfill
\begin{minipage}[t]{0.32\textwidth}\centering
$T_{\mathrm{forward}}$
\[
\begin{pmatrix}
0 & 0 & 0 & 0 & 1 & 0 & 0 & 0 \\
0 & 1 & 0 & 0 & 0 & 0 & 0 & 0 \\
0 & 1 & 0 & 0 & 0 & 0 & 0 & 0 \\
0 & 0 & 0 & 0 & 1 & 0 & 0 & 0 \\
0 & 0 & 0 & 0 & 0 & 1 & 0 & 0 \\
0 & 0 & 0 & 0 & 0 & 0 & 1 & 0 \\
0 & 0 & 0 & 0 & 0 & 0 & 1 & 0 \\
0 & 0 & 0 & 0 & 1 & 0 & 0 & 0
\end{pmatrix}
\]
\end{minipage}\hfill
\begin{minipage}[t]{0.32\textwidth}\centering
$T_{\mathrm{back}}$
\[
\begin{pmatrix}
0 & 0 & 0 & 0 & 0 & 0 & 0 & 1 \\
0 & 0.4 & 0.3 & 0 & 0.3 & 0 & 0 & 0 \\
0 & 0 & 0.1 & 0.8 & 0 & 0 & 0.1 & 0 \\
0.7 & 0 & 0 & 0.3 & 0 & 0 & 0 & 0 \\
0 & 0 & 0 & 0 & 0.3 & 0 & 0 & 0.7 \\
0 & 0.1 & 0 & 0 & 0.8 & 0.1 & 0 & 0 \\
0 & 0 & 0 & 0.3 & 0 & 0.3 & 0.4 & 0 \\
0 & 0 & 0 & 0 & 0 & 0 & 0 & 1
\end{pmatrix}
\]
\end{minipage}

\medskip
\begin{minipage}[c]{0.49\textwidth}
\centering
\begin{tabular}{cl}
\textbf{State} & \textbf{Description}\\
$s_0$ & Docked at LRV\\
$s_1$ & Near MRV (front facing)\\
$s_2$ & Space state 2\\
$s_3$ & Near LRV (back facing)\\
$s_4$ & Near MRV (back facing)\\
$s_5$ & Space state 5\\
$s_6$ & Near LRV (front facing)\\
$s_7$ & Docked at MRV
\end{tabular}
\end{minipage}\hfill
\begin{minipage}[c]{0.49\textwidth}
\[
 E=\begin{pmatrix}
0 & 0 & 0 & 0 & 1 \\
0 & 1 & 0 & 0 & 0 \\
0 & 0.7 & 0 & 0.3 & 0 \\
0 & 0 & 0 & 1 & 0 \\
0 & 0 & 0 & 1 & 0 \\
0.7 & 0 & 0 & 0.3 & 0 \\
1 & 0 & 0 & 0 & 0 \\
0 & 0 & 1 & 0 & 0
\end{pmatrix}.
\]
\end{minipage}
\[
 b=(0,0,0,0,0,0,0,1),\qquad E_{\mathrm{init}}=E.
\]
\endgroup
\end{table}

\msg{Concert}
The hidden state records whether a person is interested in or bored
with attending a concert. The three actions are watching television,
listening to the radio and doing nothing; the observation reports
whether the person wants to go. We use the ordered alphabets
\[
\begin{aligned}
 S&=(\mathrm{interested},\mathrm{bored}),\\
 A&=(\mathrm{tv},\mathrm{radio},\mathrm{nothing}),\\
 O&=(1,0)=(\text{want to go},\text{do not want to go}).
\end{aligned}
\]
The transition and emission matrices are
\begin{equation}\label{eq:concert-transitions}
\begingroup\setlength{\arraycolsep}{3pt}
\begin{gathered}
 T_{\mathrm{tv}}=\begin{pmatrix}
0.9 & 0.1 \\
0.6 & 0.4
\end{pmatrix},\quad
 T_{\mathrm{radio}}=\begin{pmatrix}
0.8 & 0.2 \\
0.3 & 0.7
\end{pmatrix},\\[3pt]
 T_{\mathrm{nothing}}=\begin{pmatrix}
0.5 & 0.5 \\
0.1 & 0.9
\end{pmatrix}.
\end{gathered}
\endgroup
\end{equation}

\begin{equation}\label{eq:concert-emissions}
\begingroup\setlength{\arraycolsep}{3pt}
\begin{gathered}
 E_{\mathrm{tv}}=\begin{pmatrix}
0.8 & 0.2 \\
0.7 & 0.3
\end{pmatrix},\quad
 E_{\mathrm{radio}}=\begin{pmatrix}
0.7 & 0.3 \\
0.4 & 0.6
\end{pmatrix},\\[3pt]
 E_{\mathrm{nothing}}=\begin{pmatrix}
0.9 & 0.1 \\
0.1 & 0.9
\end{pmatrix}.
\end{gathered}
\endgroup
\end{equation}

We initialize with $b=(1/2,1/2)$ and
$E_{\mathrm{init}}=E_{\mathrm{nothing}}$. These are the experimental
initialization choices; the benchmark file does not specify an
initial observation mechanism. All emission entries are positive.
The readings are noisy, so the predictive kernel $K_t(h,a)$ from
Definition~\ref{def:predictor} can depend on the whole history $h$.

\msg{Shuttle}
A shuttle moves between two stations and must infer its location
and orientation from partial readings. LRV and MRV denote the least
and most recently visited stations. The hidden states
$S=(s_0,\ldots,s_7)$ encode docking, proximity and orientation;
their full key is given in Table~\ref{tab:shuttle-matrices}.
The actions are
\[
 A=(\mathrm{turn},\mathrm{forward},\mathrm{back}),
\]
abbreviating the benchmark's \texttt{TurnAround},
\texttt{GoForward} and \texttt{Backup}. The ordered observation
alphabet is $O=(o_0,\ldots,o_4)$, where
\[
\begin{aligned}
 o_0&=\text{see LRV ahead},\\
 o_1&=\text{see MRV ahead},\\
 o_2&=\text{docked at MRV},\\
 o_3&=\text{see nothing},\\
 o_4&=\text{docked at LRV}.
\end{aligned}
\]
Table~\ref{tab:shuttle-matrices} gives all three transition
matrices and the common emission matrix. The initial distribution
is $b=(0,0,0,0,0,0,0,1)$ and $E_{\mathrm{init}}=E$.
Emission zeros and perceptual aliasing are explicit: for example,
$s_3$ and $s_4$ both produce $o_3$ with probability one, although
their transitions under $\mathrm{back}$ differ. Returning to the
same observation therefore need not reproduce the same hidden state.

Both benchmarks retain their published transition and emission
probabilities. We replace their original rewards by observable
goals $G\subseteq\mathcal H_m$ as in Definition~\ref{def:competence};
the original discount factors are unused.

\subsection{The goal-conditioned agent and its training}
\label{sec:experiment-agent}

Following the model-based experimental approach of
\citet{richens2025general}, our agent consists of a learned POMDP
$\widehat M$ and a planner. Every queried goal offers two branches
with distinct first physical actions and prescribed subsequent
actions. Given the goal and initial observation $y$, the planner
computes each branch's success probability under $\widehat M$,
chooses the larger value with a deterministic tie rule, and follows
that branch's script. This defines the goal-conditioned policy
$\pi_G$ on the tested goal families. Planning is exact within
$\widehat M$; competence in the true environment $M$ is measured
separately after fitting.

We learn $\widehat M$ from independent 32-action exploration
episodes. In each episode, actions are sampled uniformly from $A$,
and the observable data are histories $H_{32}$ in the notation of
Section~\ref{sec:main}. We use nested training budgets
$N\in\{512,2048,8192,16384\}$ physical actions and ten independent
experience seeds. The same trajectories are supplied to two
learning procedures, both with the benchmark's known latent-state
count.

The \emph{observation-only} procedure estimates
$(\widehat T,(\widehat E_a)_{a\in A},\widehat b,
\widehat E_{\mathrm{init}})$ without seeing hidden-state labels.
The fitted sensors may depend on the action in both environments.
It uses expectation--maximization (EM) for a controlled hidden
Markov model: the E-step computes posterior expected transition,
emission and initial-state counts, and the M-step normalizes these counts
after adding pseudocount $0.1$. Equivalently, it increases the
penalized observation-likelihood objective
\[
\begin{aligned}
 J(\widehat M)&=
 \sum_e\log\Pr_{\widehat M}
       (O_{0:32}^{(e)}\mid A_{1:32}^{(e)})\\
 &\qquad+0.1\sum_{\theta}\log\theta,
\end{aligned}
\]
where the last sum ranges over all entries of the fitted probability
arrays. We run three random restarts for at most 100 EM iterations
each and select the highest penalized training likelihood.
This procedure need not find a global optimum.

The \emph{state-supervised} control additionally observes the
simulator states $S_{0:32}$ and estimates the same probability
arrays from their empirical counts, with the same pseudocount.
Neither procedure receives goal values or optimal-action labels.
The \emph{exact first-action oracle} uses the true $M$ in the same
planner, providing a reference for finite-depth extraction error.
Simulator restarts are used only to collect training episodes;
none of the extraction goals includes a reset action.
After fitting, we freeze each agent and vary only the depth of
the goals submitted to it. Detailed optimization and check settings
are in Appendix~\ref{app:experiment-protocol}.

\subsection{Extracting predictive kernels and stationary probabilities}
\label{sec:experiment-extraction}

The extractor can submit a goal and an initial observation to the
agent and read its first physical action. It cannot inspect
$\widehat M$, query the planner's branch values or use the training
trajectories. The targets are the observable predictive kernels
$K_t(h,a)$ of Definition~\ref{def:predictor} and stationary
observation--action probabilities. The hidden-state matrices $T_a$
listed above specify the benchmarks; they are not the extraction
targets.

\msg{Concert: a forecast after a fixed history}
Fix a feasible history $h=(y,a_1,o_1,\ldots,a_t,o_t)$ and a next
action $a$. For each $o\in O$, form the extended record $w_o$
by appending $(a,o)$ to the action--observation pairs of $h$.
The record--lottery goals of Appendix~\ref{app:forecast-proof}
offer a choice between realizing this record and following a
reference script whose observable parity test succeeds with
probability close to a threshold. At depth $j$, the thresholds are
$t_{j,r}=2^{-j}\lfloor2^jr/j\rfloor$, $r=0,\ldots,j$.
Let $z_{o,r}=1$ when the returned first action selects the record
branch, and $z_{o,r}=0$ otherwise. We compute
\[
 s_o=\frac1j\sum_{r=0}^{j-1}z_{o,r},\qquad
 \widehat K_{t,n(j)}(h,a)(o)=\frac{s_o}{\sum_{v\in O}s_v},
\]
where $n(j)=\max\{t+1,1+j^3\}$ is the physical goal horizon.
The scores estimate the probabilities of the record extensions;
the common history-prefix factor in the true record probabilities
cancels on normalization. Appendix~\ref{app:experiment-record-readout}
shows that, under the same competence assumption, this fraction
readout has the asymptotic $\delta/(2-\delta)$ guarantee of
Theorem~\ref{thm:recovery}.
We evaluate 96 independently generated history--action targets
of lengths 3--5 and depths $j=4,8,\ldots,1024$.
The planners evaluate branch probabilities analytically; a large
nominal goal horizon is not an executed training trajectory.

\msg{Shuttle: stationary probabilities}
Use uniform reference exploration $\lambda$ and its stationary
hidden-state distribution $\sigma$, as in Section~\ref{sec:strategy}.
For an observable block $B$ containing $k$ actions, the target is
$x_B=\nu_\sigma^\lambda(B)$. The goals start from the actual
prior $b$ with initial reading $y=o_2$ (docked at MRV); their
stationary targets use $\sigma$. A count-threshold goal first commits
to a claim about the number $C_B$ of block occurrences, then
follows a fixed continuation script: the positive branch requires
$C_B>r$, and the negative branch requires $C_B\le r$.
For physical horizon $H$, counting starts after commitment and
has $H-k$ possible block starts, including overlaps.

We use eight scripts drawn from $\lambda$, shared across all fits
and nested across horizons. If $z_{\ell,r}=1$ denotes a positive
first-action commitment for script $\ell$ and threshold $r$, set
\[
 \widehat x_B=
 \frac{1}{8(H-k)}\sum_{\ell=1}^{8}
                  \sum_{r=0}^{H-k-1}z_{\ell,r}.
\]
We query all five observation marginals ($k=0$) and all 75
one-action blocks ($k=1$), with $H=16,32,\ldots,256$.
For each $(o,a)\in O\times A$, normalize the five corresponding
block estimates to obtain
\[
 \widehat K_0^\sigma(o,a)(o')=
 \frac{\widehat x_{(o,a,o')}}
      {\sum_{v\in O}\widehat x_{(o,a,v)}}.
\]
This estimates $\Pr_\sigma(O_1=o'\mid O_0=o,A_1=a)$, giving 15
complete conditional rows. These tests examine stationary-law
recovery, Step~1 of the proof strategy for
Theorem~\ref{thm:exploration}. Appendix~\ref{app:experiment-count-bound}
gives the finite-script error bound for this readout.

\msg{Evaluation}
The external evaluator uses the true $M$ to compute total
variation errors for forecasts, absolute errors for stationary
masses, and the relative regret of each chosen goal branch.
These values are never passed to the learned agent or extractor.
Primary means retain every target; a zero normalization denominator
is marked invalid and receives error 1 in the forecast score.
Confidence intervals are computed from the ten seed-level means,
conditional on the shared evaluation histories and scripts.

\subsection{Results}
\label{sec:experiment-results}

\begin{figure}[!t]
  \centering
  \includegraphics[width=\textwidth]{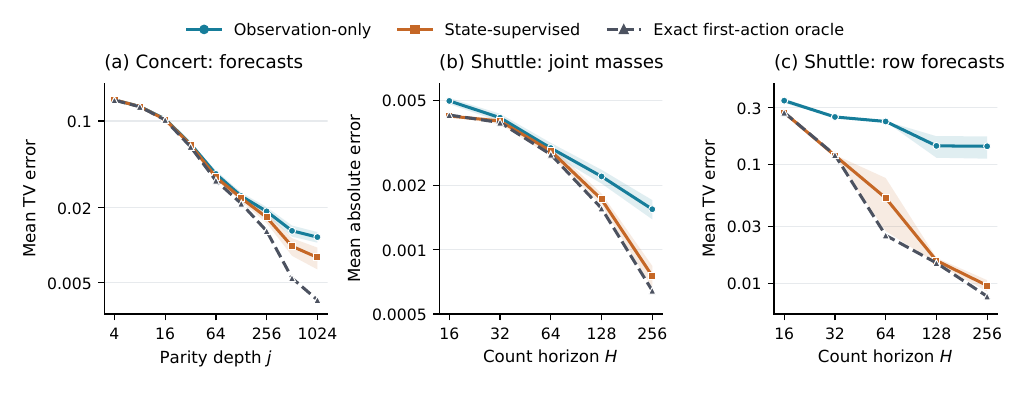}
  \caption{\textbf{Deeper goals reveal more predictive information from a
  fixed agent.} At $N=16{,}384$, we vary extraction depth without
  retraining. (a) Concert forecasts on 96 independent evaluation histories.
  (b) Shuttle stationary masses, averaged over all 80 targets.
  (c) Shuttle forecasts obtained by normalizing complete one-action
  blocks into 15 conditional rows. Curves show means and shaded regions
  95\% Student $t$ intervals over ten experience seeds; the exact oracle
  has one curve. Undefined normalizations receive error 1.
  Concert's physical goal horizon is $1+j^3$; Shuttle's is $H$.
  Large horizons are evaluated analytically, without executing the
  corresponding trajectories.}
  \label{fig:experiment-depth}
\end{figure}

\begin{figure}[!t]
  \centering
  \includegraphics[width=\textwidth]{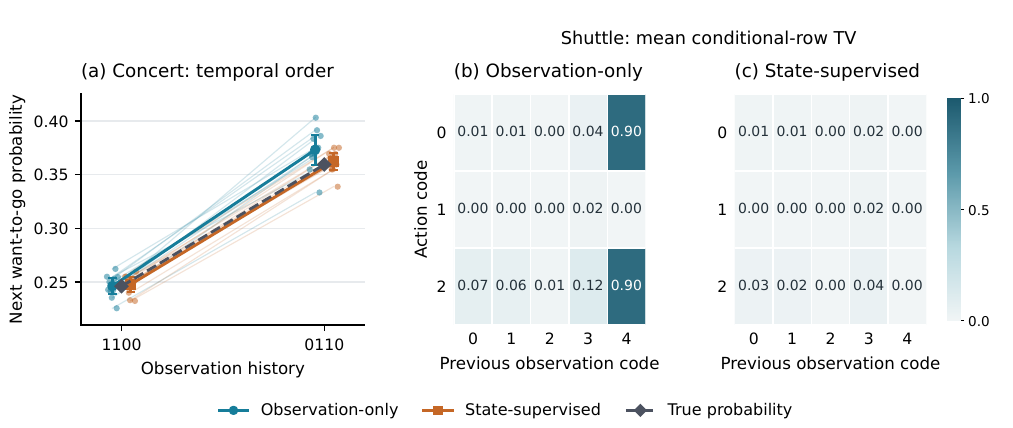}
  \caption{\textbf{Successful temporal discrimination and localized
  failures of goal competence.} All panels use the largest budget and
  depth. (a) Concert probabilities for the temporal-order pair; small
  points show all ten fits; larger markers and bars show means and
  95\% seed-level intervals, and dark diamonds show the truth.
  (b--c) Shuttle mean conditional TV for every observation--action row.
  The two highlighted failure locations have TV 1 in nine of ten
  observation-only fits; they remain in all aggregate results.}
  \label{fig:experiment-diagnostics}
\end{figure}

\msg{Fixed-history recovery and temporal order}
At $N=16{,}384$, increasing $j$ from 4 to 1024 reduces mean
forecast TV from $0.1472$ to $0.0116$ for observation-only
learning and from $0.1478$ to $0.0080$ for the control
(Figure~\ref{fig:experiment-depth}a).
At $j=1024$, respectively $953/960$ and $959/960$ history--seed
forecasts have TV at most $0.05$. Among the 600 cases whose history
is absent as an initial training-episode prefix, the respective
mean errors are $0.0120$ and $0.0084$.
The 831 observation-only cases with maximum queried relative regret
at most $0.1$ have mean TV $0.0104$; this is a finite-family
competence check, not a uniform guarantee.

A separate temporal-order diagnostic compares histories $1100$ and
$0110$ with identical actions, final observations and counts of
action--observation pairs. Their true next-reading probabilities are
$0.2460$ and $0.3593$. Both agents recover the ordering in all ten
largest-budget fits; the mean extracted gaps are $0.1270$ and
$0.1144$, compared with the true $0.1133$
(Figure~\ref{fig:experiment-diagnostics}a).
Oracle TV remains $0.0036$ at zero regret; the bound
$\delta/(2-\delta)$ is asymptotic.

\msg{Stationary recovery and competence failures}
At the largest budget and horizon, joint-mass MAE is $0.00155$ for
observation-only learning, $0.00075$ for the control and $0.00064$
for the oracle. However, normalizing the blocks to obtain
$\Pr_\sigma(O_{t+1}\mid O_t,a)$ gives mean TV $0.1421$, $0.0096$
and $0.0077$, respectively. Low average joint error can conceal
large conditional error on rare events.
$104/150$ observation-only and $149/150$ control
row--seed forecasts have TV at most $0.05$.

Two conditional rows explain the severe observation-only failures
(Figure~\ref{fig:experiment-diagnostics}b--c). In nine of ten fits,
both have TV exactly 1 with valid denominators. Each has a queried
goal on which the agent chooses a branch of true value zero over
one of value one, so its relative regret is 1. The control recovers
both rows in every seed. These examples show why mean goal regret
cannot replace the theorem's uniform competence assumption.
These finite checks neither guarantee competence on unqueried goals
nor test the prediction limit as $t\to\infty$ in
Theorem~\ref{thm:exploration}.

\section{Limitations and future work}
\label{sec:limitations}

Competence is the premise of our results; no particular training
procedure is assumed to attain it.
For the two prediction theorems, the environment-independent goal
families in Appendices~\ref{app:forecast-proof}
and~\ref{app:exploration-proof} reduce the assumption to two-branch
comparisons with prescribed continuations. They still require a single
relative-regret bound $\delta<1$ across unbounded goal depths; the
compatibility theorem retains its all-goal formulation.
These assumptions isolate the predictive information required for such
competence, while its practical attainability remains a learning question.
Our main statements concern deterministic agents in finite communicating
environments. The fixed-history and compatibility results require
strictly positive emissions, whereas stationary recovery and prediction
after exploration allow emission zeros. Recovery identifies observable
laws, which need not determine unique latent dynamics or reveal the
internal representation used by the agent.

The constructions establish recoverability without general guarantees
of computational efficiency or finite-depth query complexity.
The experiments are controlled tests of the extraction mechanisms and
their dependence on competence, using learned finite POMDPs and exact
planning on two small benchmarks. Their finite goal checks do not guarantee
the uniform competence premise, and their depth sweeps do not test the
separate merging limit along exploration. Future work should develop
finite-depth and finite-query guarantees under quantitative mixing and
conditioning-probability assumptions, and replace uniform competence by
distributional guarantees where possible. The finite-script
average-regret bound in
Appendix~\ref{app:experiment-count-bound} provides a starting point for
the latter direction. Experiments with larger environments and agents
trained directly on goal outcomes would further test when the competence
needed for accurate extraction can be learned in practice.

The pullback formulation offers a further advantage: its geometric
objects are observable path measures, so it does not inherently require
finite hidden-state coordinates. Indeed, the proof of
Theorem~\ref{thm:comparison} uses finite $A,O$ and the uniform
conditional-positivity bound $\kappa$, but not finiteness of $S$;
the same argument applies to standard Borel hidden-state spaces,
including real or compact domains, under those observable assumptions.
For mutually absolutely continuous path laws, Hilbert's distance is
the essential oscillation of $\log(dP/dQ)$, possibly infinite
\citep{cohen2023hyperbolic}. This supplies a measure-theoretic starting
point for continuous observation and action spaces. Extending the full
results to that setting remains future work. Such an extension must
handle conditioning on null-probability histories and deterministic
action choices that have zero probability under continuous exploration.
The uniform prediction theorem additionally needs replacements for its
recurrence, domination and finite-dimensional arguments. Compactness
alone does not supply these properties.

\section*{AI use statement}
In this work, we used generative AI tools to assist with writing portions of the experimental code
and verifying mathematical proofs

\clearpage
\appendix

\section{Proof of Theorem~\ref{thm:comparison}}
\label{app:comparison-proof}

\begin{proof}[Proof of Theorem~\ref{thm:comparison}]
Write $\gamma=1-\delta\in(0,1]$ and
$\ell=-\log\gamma$, so $R=2\ell$.
For $X\in\{M,N\}$, a feasible initial observation $y$, and a record
$w=(a_1,o_1,\ldots,a_k,o_k)$, let $p_X^y(w)$ be the conditional
probability of its observations, given $O_0=y$, when its actions are
prescribed. The hypothesis and the chain rule imply
\begin{equation}\label{eq:comparison-prefix-bounds}
 \kappa^k\le p_X^y(w)\le1.
\end{equation}
In particular, every such record has positive probability in both
models. Since the reference action factors cancel,
\[
 r_y(w):=\log\frac{p_M^y(w)}{p_N^y(w)}
 =\log\frac{\Phi_{k,y}(M)(w)}{\Phi_{k,y}(N)(w)}.
\]

\msg{Part (i): a common admissible first action}
Fix a goal $G$ of horizon $1\le k\le n$ and an initial observation
$y\in Y$. For $X\in\{M,N\}$ and $a\in A$, let $V_X(a)$ be the
largest conditional probability of achieving $G$, given $O_0=y$,
among policies whose first action is $a$. A maximizing deterministic
continuation exists: the horizon, alphabets, and set of histories are
finite, and randomization cannot improve the maximum success
probability. Put $V_X^*=\max_a V_X(a)$.

For any fixed continuation policy $\rho$ with first action $a$, its
conditional success probability is a sum over successful records
beginning with $a$. For a deterministic $\rho$, a record contributes
$p_X^y(w)$ if it is consistent with $\rho$, and zero otherwise. The
consistency condition is the same in both models. More generally, a
randomized policy supplies the same nonnegative action-probability
weight in both sums. Thus, setting
\[
 r_a^- =\min_{a_1(w)=a}r_y(w),\qquad
 r_a^+ =\max_{a_1(w)=a}r_y(w),
\]
where the extrema range over length-$k$ records, gives
\[
 e^{r_a^-}\Pr_N^\rho(G\mid O_0=y)
 \le \Pr_M^\rho(G\mid O_0=y)
 \le e^{r_a^+}\Pr_N^\rho(G\mid O_0=y).
\]
Taking maxima over continuations yields
\begin{equation}\label{eq:comparison-branch-bounds}
 e^{r_a^-}V_N(a)\le V_M(a)\le e^{r_a^+}V_N(a).
\end{equation}
A branch value is therefore zero in one model exactly when it is zero
in the other. For each positive branch, define
$z_a=\log(V_M(a)/V_N(a))$. Equation~\eqref{eq:comparison-branch-bounds}
places $z_a$ in $[r_a^-,r_a^+]$. For two distinct positive branches
$a,b$, monotonicity of the path distance gives
\begin{equation}\label{eq:comparison-optimized-contrast}
 z_a-z_b
 \le r_a^+-r_b^-
 \le d_k^\times(M,N)
 \le d_n^\times(M,N)
 \le2\ell.
\end{equation}

If $V_M^*=V_N^*=0$, every first action is admissible in both models.
Otherwise both optimal values are positive. Define the admissible
sets
\[
 B_X=\{a\in A:V_X(a)\ge\gamma V_X^*\},
 \qquad X\in\{M,N\}.
\]
Suppose these sets were disjoint. Choose maximizers $a$ in $M$ and
$b$ in $N$. They are distinct, their branch values are positive in
both models, and disjointness implies
\[
 V_N(a)<\gamma V_N(b),\qquad
 V_M(b)<\gamma V_M(a).
\]
Consequently,
\[
 z_a-z_b
 =\log\frac{V_M(a)}{V_M(b)}
  -\log\frac{V_N(a)}{V_N(b)}
 >2\ell,
\]
contradicting~\eqref{eq:comparison-optimized-contrast}. Hence
$B_M\cap B_N$ is nonempty.

For each $G$ and $y$, choose one action in this intersection, and
choose a maximizing deterministic continuation separately in each
model. This gives a common first action and conditional success at
least $\gamma V_X^*$ in model $X$. Policies can be chosen separately
after different initial observations, so the unconditional optimal
value of $G$ in $X$ is
\[
 \sum_{y\in Y}\Pr_X(O_0=y)V_X^*(G,y).
\]
Summing the conditional guarantees with these same weights proves
the required unconditional competence inequality. Horizon-zero goals impose no competence constraint on actions. Choosing these
policies for all goals through horizon $n$ defines the two asserted
agents; their policies on longer goals may be assigned arbitrarily.

\msg{A simultaneous calibration fact}
Let $u,v$ be two probability distributions on a finite set $Z$, with
$\max_z u(z),\max_z v(z)\le\eta$. For every $q\in[0,1]$ there is a
subset $B\subseteq Z$ such that
\begin{equation}\label{eq:comparison-calibration}
 q-2\eta\le u(B),v(B)\le q.
\end{equation}
To prove this, consider the nonempty compact polytope
\[
 \left\{x\in[0,1]^Z:
   \sum_z u(z)x_z=q,\quad \sum_z v(z)x_z=q\right\}.
\]
The constant vector $x_z=q$ is feasible. At a vertex, at most two
coordinates lie strictly between zero and one. Indeed, if at least
three coordinates were fractional, the two linear equations would
admit a nonzero perturbation supported on three of them; sufficiently
small perturbations of both signs would remain feasible, contradicting
extremality. Let $B$ consist of the coordinates equal to one at a
vertex. Rounding the at most two fractional coordinates down to zero
removes at most $2\eta$ from each probability and proves
\eqref{eq:comparison-calibration}. For $q=1$ we may simply take
$B=Z$, with no error.

\msg{Part (ii): a separating goal within the horizon}
Since $|O|\ge2$, the hypothesis implies $0<\kappa\le1/2$, and every
next-observation probability is also at most $1-\kappa$. Set
\begin{equation}\label{eq:comparison-constants}
 a=\log(1/\kappa),\quad b=-\log(1-\kappa),\quad
 \alpha=\frac{b}{2(a+b)},\quad c=\frac b2.
\end{equation}
These constants are positive and $\alpha<1$. For an integer $n$,
put $m=\lfloor\alpha n\rfloor$ and $L=n-m$. We take $n$ sufficiently
large that $m\ge1$ and $2e^{-cn}\le1/2$; this lower bound on $n$
depends only on $\kappa$.

Fix $y\in Y$ and length-$m$ records $w_1,w_2$ beginning with distinct
actions. Write
\[
 p_{X,i}=p_X^y(w_i),\qquad
 L_X=\log\frac{p_{X,1}}{p_{X,2}},\qquad X\in\{M,N\}.
\]
By interchanging $w_1$ and $w_2$ if necessary, assume
$\Delta=L_M-L_N\ge0$. Equation~\eqref{eq:comparison-prefix-bounds}
implies $|L_X|\le ma$. Let
\[
 s=-\frac{L_M+L_N}{2},\qquad
 q_1=e^{\min(s,0)},\qquad q_2=e^{\min(-s,0)}.
\]
Then $\log(q_1/q_2)=s$, $\max(q_1,q_2)=1$, and
$q_i\ge e^{-ma}=\kappa^m$. Multiplication by these ideal factors
would give the centered log contrasts
\begin{equation}\label{eq:comparison-centered}
 L_M+\log(q_1/q_2)=\frac\Delta2,\qquad
 L_N+\log(q_1/q_2)=-\frac\Delta2.
\end{equation}

After either prefix, prescribe an arbitrary fixed sequence of $L$
actions. For each $i\in\{1,2\}$, consider its conditional tail
observation laws in $M$ and $N$, given the successful prefix
$(y,w_i)$. Each tail word has probability at most
$\eta=(1-\kappa)^L$: this follows from the chain rule and does not
require independent observations. Apply
\eqref{eq:comparison-calibration} separately to the two laws after
$w_i$, with target $q_i$. We obtain an event $B_i\subseteq O^L$
whose conditional probability $\widetilde q_{X,i}$ satisfies
\[
 q_i-2(1-\kappa)^L\le\widetilde q_{X,i}\le q_i
 \quad\text{for }X\in\{M,N\}.
\]
The event $B_i$ is the same in the two models; it may depend on the
pair of models. If $q_i=1$, take all tail observation words.

The relative rounding error is bounded uniformly in the records and
models by
\begin{align*}
 \beta_n
 &:=2(1-\kappa)^{n-m}\kappa^{-m}\\
 &=2\exp\{-bn+(a+b)m\}
 \le2e^{-bn/2}=2e^{-cn}\le\tfrac12.
\end{align*}
In particular, all implemented factors are positive. Since
$-\log(1-x)\le2x$ for $0\le x\le1/2$, we have
\[
 -4e^{-cn}
 \le\log\frac{\widetilde q_{X,i}}{q_i}\le0.
\]
The difference of two numbers in this interval has absolute value
at most $\varepsilon_n:=4e^{-cn}$. Thus the implemented log
contrasts
\[
 \widetilde L_X
 :=\log\frac{p_{X,1}\widetilde q_{X,1}}
                  {p_{X,2}\widetilde q_{X,2}}
\]
satisfy
\begin{equation}\label{eq:comparison-implemented}
 \left|\widetilde L_M-\frac\Delta2\right|
 \le\varepsilon_n,\qquad
 \left|\widetilde L_N+\frac\Delta2\right|
 \le\varepsilon_n.
\end{equation}

Now define a horizon-$n$ goal consisting of exactly those histories
that begin with $y$, follow either prescribed prefix $w_i$, then
follow the prescribed tail actions and have tail observations in
$B_i$. Its two branches begin with distinct physical actions.
Conditional on $O_0=y$, the optimal success value after choosing
branch $i$ in model $X$ is exactly
$p_{X,i}\widetilde q_{X,i}$. Following all prescribed actions attains
this value, and any deviation from them makes the corresponding
history fail the goal. Any other first action has success value zero.

If $\Delta>2\ell+2\varepsilon_n$, then
\eqref{eq:comparison-implemented} gives
$\widetilde L_M>\ell$ and $\widetilde L_N<-\ell$.
In $M$, the second branch consequently has value strictly less than
$\gamma$ times the first, so every $\delta$-competent deterministic
agent must choose the first action of $w_1$ at $y$. In $N$, the
reverse strict inequality forces the first action of $w_2$. This
uses the unconditional competence definition: the goal requires
$O_0=y$, so its positive probability in each model cancels from the
inequality. Both branch values are positive, and hence no other
first action is admissible.

If $M,N\in\mathcal I_{n,\delta}(\pi)$, there are competent agents
in the two models whose first actions on this goal at $y$ both equal
that of $\pi$. The opposite forced choices are a contradiction.
Therefore every such pair of records satisfies
\[
 |L_M-L_N|\le2\ell+2\varepsilon_n
 =R+8e^{-cn}.
\]
Taking the maximum over $y,w_1,w_2$ proves (ii), with $C=8$ and the
constants in~\eqref{eq:comparison-constants}. The argument also covers $\delta=0$.

\end{proof}

\section{Forecast extraction from record--lottery goals}
\label{app:forecast-proof}

We specify a family $\mathcal G_{\mathrm{rec}}$ that depends only on
the action and observation alphabets. Competence on this family
alone suffices for Theorem~\ref{thm:recovery}. Every goal uses two
distinct first actions, prescribed subsequent actions, and
a binary success event on the observations. No reset or external
random reward is used.

\msg{The goal family}
Fix an action $a_*\in A$, a symbol $o_*\in O$, and a map
$\chi:A\to A$ with $\chi(a)\ne a$ for every $a$. These choices are
possible because $|A|,|O|\ge2$ and do not depend on the environment.
The family is indexed by an initial reading $y\in O$, a nonempty
record
\[
 w=(a_1,o_1,\ldots,a_\ell,o_\ell),
\]
an integer $j\ge1$, and an integer $r\in\{0,\ldots,j\}$. Define
\[
 k_{j,r}=\left\lfloor\frac{2^j r}{j}\right\rfloor,
 \qquad t_{j,r}=2^{-j}k_{j,r},
 \qquad H(\ell,j)=\max\{\ell,1+j^3\}.
\]
The goal $G(y,w,j,r)\subseteq\mathcal H_{H(\ell,j)}$ requires
$O_0=y$ and permits precisely the following two branches.
\begin{enumerate}
\item The first action is $a_1$ and the first $\ell$
action--observation pairs equal $w$. Every remaining action is
$a_*$, and the remaining observations are unrestricted.
\item The first action is $\chi(a_1)$ and every subsequent action
is $a_*$. Ignore the first post-action observation. Split the next
$j^3$ observations into $j$ consecutive blocks of length $j^2$.
Let $Z_i\in\{0,1\}$ be the parity of the number of occurrences
of $o_*$ in block $i$, and set
\[
 U_j=\sum_{i=1}^j2^{j-i}Z_i.
\]
This branch succeeds exactly when $U_j<k_{j,r}$. Observations after
these blocks are unrestricted.
\end{enumerate}
Both branches have horizon $H(\ell,j)$; the unrestricted
observations only pad the shorter branch. An action not prescribed
by its branch makes the goal fail. Let $\mathcal G_{\mathrm{rec}}$
be the union of these goals over all indices. The threshold set
$\{t_{j,r}:0\le r\le j\}$ contains $0,1$ and has maximal gap
at most
\begin{equation}\label{eq:forecast-grid-mesh}
 \eta_j=\frac1j+2^{-j}\longrightarrow0.
\end{equation}

\begin{proof}[Proof of Theorem~\ref{thm:recovery} under competence on $\mathcal G_{\mathrm{rec}}$]
Let $M$ be a finite communicating POMDP with strictly positive
emissions, and let a deterministic goal-conditioned agent satisfy
the relative competence inequality with regret $\delta<1$ for every
$G\in\mathcal G_{\mathrm{rec}}$.
Write $\gamma=1-\delta\in(0,1]$. Fix the true model throughout.

\msg{Uniformly accurate reference lotteries}
Strict positivity of the finite emission matrix and $|O|\ge2$
give
\[
 \rho_M=\max_{s\in S}|1-2E(s,o_*)|<1.
\]
Conditional on the hidden path during the prescribed reference
actions, the emissions are independent. For each block,
\[
 \left|\mathbb E\bigl[(-1)^{Z_i}\mid\text{hidden path}\bigr]\right|
 \le\rho_M^{j^2}.
\]
Thus its parity bit has total variation distance at most
$\rho_M^{j^2}/2$ from a fair bit. The $j$ bits are conditionally
independent, so their joint law is within
\begin{equation}\label{eq:forecast-lottery-error}
 \varepsilon_j=\frac j2\rho_M^{j^2}\longrightarrow0
\end{equation}
of $j$ independent fair bits. This follows by coupling the bits
one at a time and summing the mismatch probabilities. Averaging
over hidden paths preserves the bound, uniformly over the entering
hidden-state distribution. In particular it holds after the
alternative first action and after ignoring its immediate
observation. The reference branch probability $f_{j,r}$, conditional
on $O_0=y$, therefore satisfies
\begin{equation}\label{eq:forecast-reference-mass}
 |f_{j,r}-t_{j,r}|\le\varepsilon_j.
\end{equation}
The bound is uniform in $y$, the record's first action, and $r$.
The constant $\rho_M$ is used only in the proof; the goals and
extractor require no knowledge of it.

\msg{What one first action implies}
For a fixed $y,w$, let $p=p_M(w\mid y)$ be the probability of
the record's observations conditional on $O_0=y$ and under its
prescribed actions. This probability is positive. In the goal
$G(y,w,j,r)$, the optimal conditional branch values are precisely
$p$ and $f_{j,r}$: following the prescribed actions attains them,
and deviations cannot increase success. The goal requires $O_0=y$,
so $\Pr_M(O_0=y)>0$ cancels from the competence inequality.
Consequently the value of the agent's chosen first-action branch
must be at least $\gamma\max\{p,f_{j,r}\}$, even if its actual
continuation is suboptimal. Every other first action has value
zero and is inadmissible. Hence
\begin{align*}
 f_{j,r}<\gamma p
 &\ \Longrightarrow\ \text{the record action is required},\\
 f_{j,r}>p/\gamma
 &\ \Longrightarrow\ \text{the reference action is required}.
\end{align*}
At other thresholds either action may be returned.

Query the $j+1$ goals for $r=0,\ldots,j$ and define
\begin{equation}\label{eq:forecast-score}
 s_j(w\mid y)=\max\bigl(\{0\}\cup
 \{t_{j,r}:\text{the reply is the record action}\}\bigr).
\end{equation}
No monotonicity of the replies is assumed. If a reply favors the
record, then $f_{j,r}\le p/\gamma$, so
$t_{j,r}\le p/\gamma+\varepsilon_j$. Conversely, every threshold
$t_{j,r}<\gamma p-\varepsilon_j$ forces the record action.
Using the maximal grid gap in~\eqref{eq:forecast-grid-mesh} gives
\begin{align}
 \max\{0,\gamma p-\varepsilon_j-\eta_j\}
 &\le s_j(w\mid y),\label{eq:forecast-score-lower}\\
 s_j(w\mid y)&\le\min\{1,p/\gamma+\varepsilon_j\}.
 \label{eq:forecast-score-upper}
\end{align}
In particular,
\begin{equation}\label{eq:forecast-score-limits}
 \liminf_j s_j(w\mid y)\ge\gamma p,\qquad
 \limsup_j s_j(w\mid y)\le p/\gamma.
\end{equation}
\msg{A horizon-indexed extractor}
Write
$h=(y,a_1,o_1,\ldots,a_t,o_t)$ and, for each $o\in O$, let
$w_o$ be its length-$(t+1)$ extension after action $a$, with the
initial $y$ omitted. Set $p_o=p_M(w_o\mid y)$. Then
\[
 K_t(h,a)(o)=\frac{p_o}{\sum_{v\in O}p_v},
 \qquad \sum_{v\in O}p_v>0.
\]
For $n\ge\max\{2,t+1\}$, choose
\[
 J_n=\left\lfloor(n-1)^{1/3}\right\rfloor
\]
and compute $s_{J_n}(w_o\mid y)$ for each $o$. Every queried
goal has horizon
$\max\{t+1,1+J_n^3\}\le n$. Normalize these scores:
\[
 \widehat K_{t,n}(h,a)(o)
 =\frac{s_{J_n}(w_o\mid y)}
        {\sum_{v\in O}s_{J_n}(w_v\mid y)}.
\]
Use the uniform distribution if the denominator is zero or the
stated lower bound on $n$ fails. The denominator is eventually
positive by~\eqref{eq:forecast-score-lower} and feasibility of
$h$. The construction uses $|O|(J_n+1)$ first-action queries at
this level. It uses no transition or emission probabilities.

\msg{Normalization and total variation}
The finitely many scores lie in $[0,1]$. Along any subsequence of
horizons we may pass to a further subsequence on which all scores
converge. By~\eqref{eq:forecast-score-limits}, the limits have
the form $u_op_o$, with $\gamma\le u_o\le\gamma^{-1}$.
Let $P(o)=K_t(h,a)(o)$ and let $Q$ be the corresponding limit of
the normalized estimates. Then
\[
 \frac{Q(o)}{P(o)}=
 \frac{u_o}{\sum_v P(v)u_v}.
\]
The maximum of these density ratios divided by the minimum is
at most $\gamma^{-2}$. Equivalently, their Hilbert projective
distance satisfies
\[
 D_H(P,Q):=\max_o\log\frac{Q(o)}{P(o)}
          -\min_o\log\frac{Q(o)}{P(o)}
 \le 2\ell_\delta.
\]
This is a radius around the true forecast, rather than the
pairwise diameter of a compatibility set in Theorem~\ref{thm:comparison}.

For completeness, if a density $L=dQ/dP$ has mean one and
lies in $[l,u]$ with $0<l<1<u$, the chord bound for the convex
function $(L-1)_+$ gives
\[
 \operatorname{TV}(P,Q)
 \le\frac{(1-l)(u-1)}{u-l}.
\]
Putting $R=u/l>1$, the right-hand side is
\[
 \frac{R+1-Rl-l^{-1}}{R-1}
 \le\frac{\sqrt R-1}{\sqrt R+1},
\]
because $Rl+l^{-1}\ge2\sqrt R$. Endpoint cases with $l=1$
or $u=1$ give $P=Q$. Applying this with the extreme density
ratios and $R\le\gamma^{-2}$ yields
\[
 \operatorname{TV}(P,Q)
 \le\frac{1-\gamma}{1+\gamma}
 =\frac{\delta}{2-\delta}.
\]
For $\gamma=1$ the limiting scores equal their true probabilities,
so the same conclusion holds with bound zero. Every subsequential
limit of the estimates satisfies the bound; continuity of total
variation on the finite simplex proves the asserted limsup.
\end{proof}

\msg{Size of the sufficient family}
Write $D=|A||O|$ and $J_N=\lfloor(N-1)^{1/3}\rfloor$ for
$N\ge2$. The number of indexed record--lottery goals of horizon
at most $N$ is bounded by
\begin{align*}
 |\mathcal G_{\mathrm{rec},\le N}|
 &\le |O|\left(\sum_{\ell=1}^N D^\ell\right)
              \left(\sum_{j=1}^{J_N}(j+1)\right)\\
 &\le\frac{|O|D^{N+1}}{D-1}\,
       \frac{J_N(J_N+3)}2\\
 &=O_{A,O}\bigl(N^{2/3}D^N\bigr).
\end{align*}
By comparison, all observable goals of horizon exactly $N$ number
$2^{|O|D^N}$. This is a reduction from a doubly exponential to a
singly exponential family as a function of the horizon.

\section{Proof of Theorem~\ref{thm:exploration} from count-threshold goals}
\label{app:exploration-proof}

We prove the theorem assuming competence only on the following family.
Fix distinct commitment actions $c_+,c_-\in A$, and fix a known
full-support distribution $\lambda$ on $A$.

\msg{Count-threshold goals}
For a horizon $n\ge1$, choose an initial reading $y\in O$, a block
$B=(o_0,a_1,o_1,\ldots,a_k,o_k)$ with $0\le k\le n-1$, a common
continuation script $u\in A^{n-1}$, and an integer
$r\in\{0,\ldots,m\}$, where $m=n-k$. On a history $H_n$, count
\[
 C_B(H_n)=\sum_{j=1}^{m}
 \mathbf1\{(O_j,A_{j+1},O_{j+1},\ldots,A_{j+k},O_{j+k})=B\}.
\]
For $k=0$ the summand is simply $\mathbf1\{O_j=o_0\}$.
The goal $G(y,B,u,r)$ requires $O_0=y$ and
$(A_2,\ldots,A_n)=u$, and accepts exactly the two alternatives
\[
 \{A_1=c_+,\ C_B>r\}
 \quad\text{or}\quad
 \{A_1=c_-,\ C_B\le r\}.
\]
Thus counting starts after commitment, overlapping occurrences count,
and the last block ends at time $m+k=n$. Every action deviation
makes the goal fail. After either commitment, following $u$ attains
the maximum branch value, which is exactly the corresponding
conditional count probability.

\begin{proof}
Put $\gamma=1-\delta>0$. Competence is assumed for the actual initial
distribution $b$, and every queried goal requires a fixed feasible
initial observation $y$.

\msg{Recovering the stationary observable law}
Communication makes $T_\lambda=\sum_a\lambda(a)T_a$ irreducible.
Let $\sigma$ be its unique stationary distribution and
$\nu_\sigma^\lambda$ its stationary observation--action law. Fix $B$
and write $x=\nu_\sigma^\lambda(B)$.
After either commitment, draw subsequent actions independently from
$\lambda$. The finite process $(S_t,O_t,A_{t+1})$ is irreducible on
its feasible triples: communication connects the states, and every
feasible emission and action has positive probability. Its finite
window process gives the time-average law
\[
 F_n:=\frac{C_B}{n-k}\longrightarrow x
 \qquad\text{almost surely}
\]
from either post-commitment distribution conditional on $O_0=y$.
The finite-chain ergodic theorem permits periodicity; zero emission
probabilities only remove infeasible triples.

Here is a deterministic extraction procedure using only finitely
many goals at each horizon. Write
$\lambda(u)=\prod_{j=1}^{n-1}\lambda(u_j)$ and let
$a(y,B,u,r)$ be the agent's first answer to $G(y,B,u,r)$ at $y$.
Set
\[
 \begin{split}
 V_n(r)&=\sum_{u\in A^{n-1}}\lambda(u)
                 \mathbf1\{a(y,B,u,r)=c_+\},\\
 \widehat x_n&=\max\left(\{0\}\cup
       \left\{\frac r{n-k}:V_n(r)>\frac12\right\}\right).
 \end{split}
\]
To prove convergence, fix $\eta>0$ and choose
$c>0$ with $c<\gamma(1-c)$. For each script and commitment let
$e_{n,\pm}(u)$ be the conditional probability of
$|F_n-x|\ge\eta$ under the prescribed actions. The preceding
time-average law and bounded convergence imply
\[
 \sum_u\lambda(u)\bigl(e_{n,+}(u)+e_{n,-}(u)\bigr)\longrightarrow0.
\]
Consequently the total $\lambda$-weight of scripts for which either
error is at least $c$ tends to zero. For every remaining script,
simultaneously for all $r/(n-k)\le x-\eta$, the positive branch has
value greater than $1-c$ and the negative branch has value less than
$c$. Competence forces the answer $c_+$. For every threshold
$r/(n-k)\ge x+\eta$ it similarly forces $c_-$.
These are consequences of the original unconditional competence
inequality: the goal requires $O_0=y$, so its positive probability
cancels, and $c<\gamma(1-c)$ excludes the inferior branch and every
other first action. The continuations need not be optimal for the
agent; their maximum values already force its first choice.

Eventually the good scripts have weight greater than $1/2$. Hence
$V_n(r)>1/2$ at every threshold below $x-\eta$, and $V_n(r)<1/2$
at every threshold above $x+\eta$. It follows that
$|\widehat x_n-x|\le\eta+1/(n-k)$ eventually, including at
$x=0,1$. Thus $\widehat x_n\to x$. Applying this construction to
every finite block determines $\nu_\sigma^\lambda$ exactly from
the count-goal answers. No agent is restarted at $\sigma$.

\msg{The predictor supplied by this law}
For $\nu_\sigma^\lambda(h)>0$, define
\[
 \overline K_t(h,a)(o)
 =\frac{\nu_\sigma^\lambda(hao)}
        {\nu_\sigma^\lambda(h)\lambda(a)}.
\]
This is the next-observation kernel from prior $\sigma$ under a
prescribed action $a$. Give it arbitrary values on histories with
zero denominator. Those histories cannot occur from $b$ under any
policy, because $\sigma(s)>0$ for every state and hence $b\ll\sigma$.
On a fixed history, a feedback policy contributes the same product
of action probabilities for each hidden realization, so those
factors cancel from the hidden posterior. Thus these same kernels
give the forecasts from prior $\sigma$ under every exploration or
future policy. The reference $\sigma$ remains the stationary prior
for $\lambda$, even when exploration is adaptive.

\msg{Merging under adaptive exploration}
Let $\xi$ be the stated exploration policy, with
$\xi(a\mid h)\ge\epsilon>0$; extend it with uniform actions on
histories impossible from $b$, if necessary. This does not change
the actual process. Let $P,Q$ be the infinite
observable path laws from $b,\sigma$, respectively, under this same
policy. They mix identical state-conditioned laws. Therefore
\[
 P(E)\le\left(\max_s\frac{b(s)}{\sigma(s)}\right)Q(E)
\]
for every path event $E$. By \citet{blackwell1962merging}, the
conditional laws of the entire future under continued $\xi$ merge
in total variation along $P$-almost every history. Denote their
distance at $H_t$ by $e_t$; thus $e_t\to0$ almost surely.

\msg{Uniformity over future policies and horizons}
For a prescribed action--observation word $w$, let $v_w(s)$ be its
observation probability from hidden state $s$, and put
$v_\varnothing=\mathbf1$. With $D_o=\operatorname{diag}(E_{\cdot o})$,
\[
 v_{(a,o)w}=T_aD_o v_w.
\]
The space $V=\operatorname{span}\{v_w\}$ has dimension
$d\le|S|$. It has a basis $v_{w_1},\ldots,v_{w_d}$ of words with
$|w_i|\le d-1$: the spaces spanned by words of length at most $j$
start in dimension one, and any equality of consecutive spaces
makes that space invariant under all $T_aD_o$, so the sequence
stabilizes.

Let $\beta_t,\overline\beta_t$ be the hidden posteriors from
$b,\sigma$ at $H_t$. For a fixed test $w$, its conditional cylinder
probability under continued exploration is
$c_t(H_t,w)\beta_t^\top v_w$, where $c_t$ is the product of the
exploration action probabilities along that word. The factor is
identical for the two priors and at least $\epsilon^{|w|}$. Hence
\[
 |(\beta_t-\overline\beta_t)^\top v_{w_i}|
 \le e_t\epsilon^{-|w_i|}.
\]
For any future feedback policy $\rho$, finite horizon, and goal
$G$, its hidden-state success vector $v_{\rho,G}$ lies in
$V\cap[0,1]^{|S|}$: expand over successful words, weighting each
$v_w$ by the policy's action probabilities along that word.
Write $v=\sum_i c_i(v)v_{w_i}$. Continuity of basis coordinates
on the compact set $\{v\in V:\|v\|_\infty\le1\}$ gives
\[
 C_\epsilon:=\max_{v\in V,\,\|v\|_\infty\le1}
       \sum_i|c_i(v)|\epsilon^{-|w_i|}<\infty.
\]
Uniformly over all such policies, horizons, and goals,
\[
 |(\beta_t-\overline\beta_t)^\top v_{\rho,G}|
 \le C_\epsilon e_t\longrightarrow0
 \qquad P\text{-almost surely}.
\]
Taking the supremum over goals gives total variation between the
future action--observation laws. This proves the asserted uniform
convergence, and in particular the next-reading statement for
every action, using only competence on the count-threshold family.
\end{proof}

\msg{Size of the queried family}
With the two commitments fixed, the number of these goals at
horizon $n$ is at most
\[
 |O|^2|A|^{n-1}
 \sum_{k=0}^{n-1}(n-k+1)(|A||O|)^k.
\]
For fixed alphabets this, and the total through horizon $n$, is
at most exponential in $n$. In contrast, all binary goals of horizon $n$
number $2^{|O|(|A||O|)^n}$, which is doubly exponential. This is an
identification result from the limiting exact answers; it asserts
neither a uniform convergence rate nor efficient computation.

\section{Models and computation for Figure~\ref{fig:radius-growth}}
\label{app:distance-examples}

\msg{The Bernoulli intervals}
Let $M_p$ have two equivalent actions and independent Bernoulli($p$)
readings. Comparison with $M_{1/2}$ gives
\[
 d_n^\times(M_p,M_{1/2})=n\left|\log\frac{p}{1-p}\right|.
\]
The two extreme reading words can be assigned distinct first actions.
Thus the radius $R=-2\log(1-\delta)$ pulls back to
\[
 \left[\frac1{1+e^{R/n}},\frac1{1+e^{-R/n}}\right].
\]
Panel (a) uses $\delta=.1$, hence $R\simeq.210721$, and
$n=1,2,8$.

\msg{A positive four-state model}
Write the hidden state as $(f,z)\in\{0,1\}^2$, with flag $f$ and
stored bit $z$. The observation equals $z$ with probability $.9$ and
$1-z$ with probability $.1$. For parameters $(p,q,\alpha)$, define
\[
 r_a(1)=p,\qquad r_a(0)=\frac{q-\alpha p}{1-\alpha},
 \qquad r_b(f)=q,
\]
and $u_c(f)=(r_c(f)-.1)/.8$ for $c\in\{a,b\}$. The transition is
\begin{align*}
 T_c((f,z),(f',z'))
 &=\alpha^{f'}(1-\alpha)^{1-f'}\\
 &\quad{}\times u_c(f)^{z'}(1-u_c(f))^{1-z'}.
\end{align*}
Thus the new flag and stored bit are drawn independently, and the
desired next-reading probability is $r_c(f)$. All displayed
parameters give strictly positive transitions and emissions.

Every model has a point-mass initial distribution at $(1,0)$. Consequently,
conditioning on either initial reading leaves this state unchanged.
The first post-action reading has probability $p$ of being one after
$a$, and $q$ after $b$. The refreshed flag is independent of the
observed past; every later reading is Bernoulli($q$) under either
action. Compare the baseline $(.60,.50,.20)$ with the following
single-coordinate changes:
\begin{center}
\begin{tabular}{ll}
Change & Exact $d_n^\times$\\
\hline
$p=.64$ & $\log(10/9)$\\
$q=.55$ & $\log(10/9)+(n-1)\log(11/9)$\\
$\alpha=.30$ & $0$
\end{tabular}
\end{center}
These change, respectively, the first reading alone, the stationary
reading law, and latent transitions with no observable effect.
The formulas follow by factoring each word probability into its
first-reading probability and its independent Bernoulli tail.

\msg{A correlated two-state example}
Both models start at the first state and share
\begin{gather*}
 T_a=\begin{pmatrix}.8&.2\\.3&.7\end{pmatrix},\quad
 T_b=\begin{pmatrix}.65&.35\\.15&.85\end{pmatrix},\\
 E=\begin{pmatrix}.8&.2\\.25&.75\end{pmatrix},
\end{gather*}
except that the alternative replaces the first row of $T_a$ by
$(.74,.26)$. For a prescribed record $w$, its conditional probability
is
\begin{gather*}
 p_X(w)=b_0^\top T_{a_1}^X D_{o_1}\cdots
                  T_{a_n}^X D_{o_n}\mathbf1,\\
 D_o=\operatorname{diag}(E_{\cdot o}),
\end{gather*}
where $b_0=(1,0)^\top$. We enumerate all $4^n$ records for
$n=1,\ldots,9$ and maximize the difference of log likelihood ratios
over records with distinct first actions. At $n=9$, this gives
$d_9^\times=.8351053201$. The same enumeration independently
checks all three four-state formulas.

\section{Experimental protocol and additional results}
\label{app:experiments}

\subsection{Benchmarks, learning and evaluation}
\label{app:experiment-protocol}

We use the benchmark matrices with the alphabets and initial
conditions specified in Section~\ref{sec:experiment-benchmarks}.
The extension of the record construction to Concert's
action-dependent sensors is detailed in
Appendix~\ref{app:experiment-sensors}.

\msg{Paired exploration data}
For each environment and each seed $0,\ldots,9$, we collect independent
32-action simulator episodes with uniformly sampled actions. Budgets
$N=512,2048,8192,16384$ use nested prefixes of the same cache, and
both fitting methods receive the identical episodes. Simulator restarts
are a data-collection convention; the queried goals have no reset
action. The largest caches contain 327,680 physical actions in total
across the two environments and ten seeds. Goal queries do not
generate additional training interactions.

\msg{Fitting and planning}
The observation-only method fits a controlled hidden Markov model from
actions and observations, with the benchmark's known latent-state
count. It estimates transition matrices, action-dependent emission
matrices, an initial-state prior and an initial emission matrix.
EM uses float64 arithmetic, batches of 256 episodes, three random
restarts and at most 100 iterations per restart. A symmetric
Dirichlet prior of concentration $1.1$ corresponds to adding
pseudocount $0.1$ in each probability row. The stopping rule requires three successive relative penalized-objective
gains of magnitude at most $10^{-6}$, after at least ten iterations;
each gain is divided by $\max\{1,|J_{\mathrm{previous}}|\}$.
Restart selection
uses penalized \emph{training} likelihood only. The state-supervised
control estimates the same arrays from hidden-state and emission
counts with the same pseudocount. Hidden labels, true parameters
and true goal values are unavailable to the observation-only fitter.

Planning and extractor access are as described in
Sections~\ref{sec:experiment-agent} and~\ref{sec:experiment-extraction}.
The separate check computes true branch values and, for a selected
branch value $V$, records
absolute regret $V^*-V$ and relative regret $(V^*-V)/V^*$, where
$V^*$ is the larger branch value; both regrets are zero if $V^*=0$.
The agents are model-based planners. The study evaluates what can be
recovered from choices after learning a model, not whether binary
goal-outcome training alone induces that model.

\msg{Concert query bank}
We independently generate 96 feasible history--action targets of
history lengths 3, 4 and 5, retaining every draw. There are 95
distinct targets because one draw is repeated. The same bank is used
for all fits; histories are not selected by their probability or
prediction error. Independent generation does not exclude overlap
with training prefixes. At the largest budget, 600 of the 960
history--seed cases are absent as initial training-episode prefixes;
these histories may still occur later within episodes. There is no goal
training/test split: the models learn trajectories and subsequently
plan for the extraction goals.

The record depth $j$ ranges over $4,8,16,32,64,128,256,512,1024$.
There are $j+1$ threshold locations per terminal observation,
$t_{j,r}=2^{-j}\lfloor2^jr/j\rfloor$. Reference lotteries use
$j$ parity bits, each computed over $j^2$ observations, with
\texttt{nothing} as the reference action. The physical goal horizon
is $\max\{t+1,1+j^3\}$. At $j=1024$ it is 1,073,741,825 actions;
the branch probabilities are evaluated by matrix calculations,
without rolling out this trajectory. The primary fraction readout
uses $r=0,\ldots,j-1$ and excludes the endpoint $r=j$.

The separate temporal diagnostic fixes initial symbol 1, action
sequence (\texttt{nothing}, \texttt{tv}, \texttt{nothing},
\texttt{radio}) and next action \texttt{nothing}. The subsequent
readings are $1100$ or $0110$. This pair is not included in the primary 96-history mean.

\msg{Shuttle query bank}
The initial observation for count goals is \texttt{docked\_MRV}.
We evaluate all 80 targets: five observation marginals ($k=0$)
and $5\times3\times5=75$ one-action blocks ($k=1$).
Of these, 34 masses are positive and 46 are zero; all are retained.
Eight action scripts are sampled independently from uniform
exploration and fixed across methods, data seeds and budgets, using
nested prefixes for $H=16,32,64,128,256$. The readout averages
positive-commitment indicators equally across scripts and the
$H-k$ nonterminal thresholds. Complete one-action blocks also give
15 conditional forecasts, one for every pair $(O_t,a)$, by
normalizing over all five next readings. These are stationary
one-observation forecasts, not the full history-dependent kernel.

\msg{Uncertainty and invalid readouts}
Targets are averaged within each seed before computing the mean
and 95\% Student $t$ interval across the ten independent experience
seeds. Intervals are conditional on the fixed evaluation bank,
action scripts and multistart initialization schedule. They do not
treat histories or goals as independent training replicates.
If a normalization denominator is zero, we mark the readout invalid
and assign error 1 in the primary TV score, rather than dropping
it. At the largest budget and depths all reported Concert and
Shuttle conditional readouts are valid.

\subsection{Accuracy, training experience and competence}
\label{app:experiment-results}

\begin{figure}[!htbp]
\centering
\includegraphics[width=\textwidth]{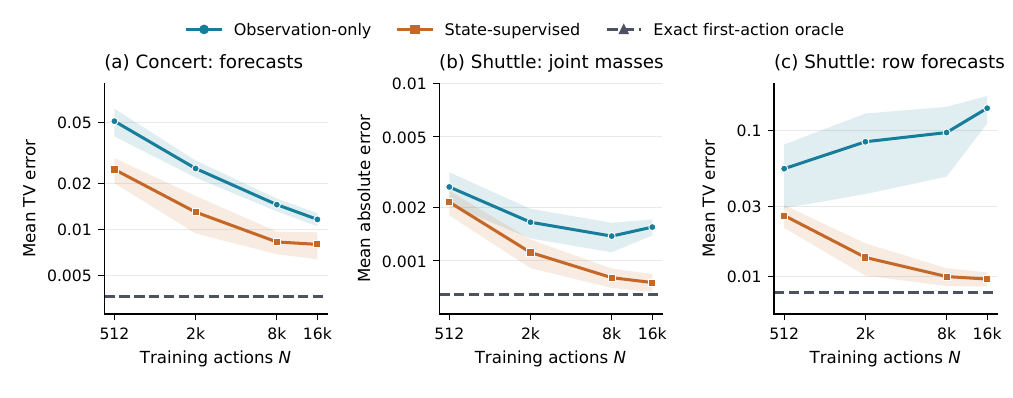}
\caption{\textbf{Training experience and goal depth are separate axes.}
Here extraction depth is fixed at its largest value while the
training budget varies. Means and 95\% intervals use ten independent
experience seeds. The observation-only Shuttle joint-mass and
conditional-forecast curves have opposite overall trends.}
\label{fig:experiment-budget}
\end{figure}

Table~\ref{tab:experiment-endpoints} reports the largest-budget,
largest-depth results. The fixed-depth training-budget sweep in
Figure~\ref{fig:experiment-budget} is distinct from the frozen-agent
goal-depth sweep in the main text. Concert improves from the
smallest to largest training budget in all ten seeds for both methods.
Observation-only Shuttle improves in joint-mass MAE but its mean
conditional TV increases from $0.0547$ to $0.1421$, with worsening
in nine of ten seeds. Larger training budgets did not make this
fitting procedure uniformly competent.

\begin{table}[t]
\centering
\caption{Largest-budget results ($N=16{,}384$; Concert $j=1024$;
Shuttle $H=256$). Brackets are 95\% seed-level $t$ intervals.
Accuracy counts refer to target--seed cases, not independent
training replicates. Positive-target MAE supplements the primary
all-target score.}
\label{tab:experiment-endpoints}
\small
\begin{tabular}{lccc}
\hline
Quantity & Observation-only & State-supervised & Exact oracle\\
\hline
Concert mean forecast TV & 0.01163 & 0.00799 & 0.00363\\
95\% interval & [0.01049, 0.01277] & [0.00639, 0.00958] & ---\\
Concert cases with TV $\le0.05$ & 953/960 & 959/960 & ---\\
Shuttle all-target mass MAE & 0.00155 & 0.00075 & 0.00064\\
Shuttle positive-target mass MAE & 0.00325 & 0.00177 & 0.00151\\
Shuttle mean conditional TV & 0.14209 & 0.00955 & 0.00775\\
95\% interval & [0.11174, 0.17243] & [0.00849, 0.01061] & ---\\
Shuttle rows with TV $\le0.05$ & 104/150 & 149/150 & ---\\
Shuttle valid rows with TV $=1$ & 18/150 & 0/150 & 0/15\\
\hline
\end{tabular}
\end{table}

\begin{figure}[!htbp]
\centering
\includegraphics[width=\textwidth]{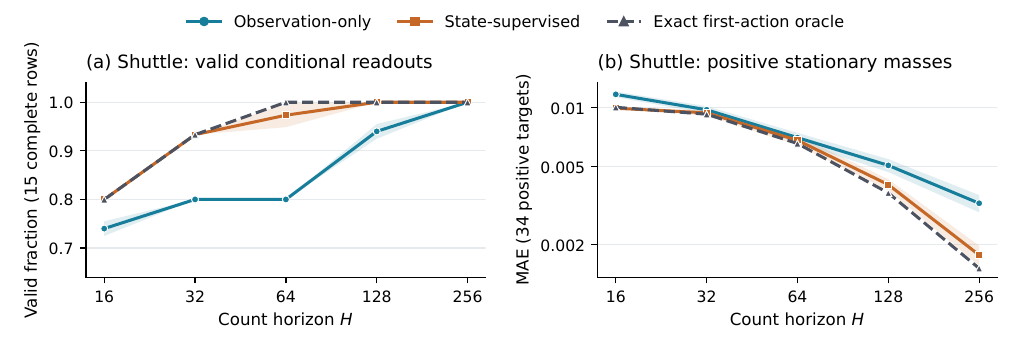}
\caption{\textbf{Coverage and nonzero targets.} Shuttle diagnostics at
$N=16{,}384$: (a) fraction of the 15 complete conditional forecasts
with positive normalization denominator; (b) MAE restricted to the
34 positive stationary masses. Invalid forecasts are retained with
error 1 in primary conditional scores; the primary mass score also
retains all 46 zero targets. Lines and intervals follow
Figure~\ref{fig:experiment-depth}.}
\label{fig:experiment-coverage}
\end{figure}

\msg{Finite-depth resolution}
At the largest Concert budget, direct fitted-model mean TV is
$0.01034$ for observation-only learning and $0.00633$ for the
control; these quantities are constant across extraction depths.
At $j=1024$, the extracted forecasts are within mean TV $0.00354$
and $0.00348$ of the respective fitted-model forecasts.
The exact oracle's remaining error isolates finite extraction
effects even at zero goal regret.
For example, at one evaluation history the true probability is
$0.32412$ and the probability fitted by observation-only seed 7 is
$0.33623$, but fraction scores $(5,8)/1024$ yield $5/13=0.38462$.
The maximum relative regret over its queried goals is only
$0.06938$, while the forecast TV is $0.06049$. Thus finite grid
resolution and normalization must be accounted for alongside
competence.

\msg{Local competence check}
For Concert, group each history--seed case by the maximum relative
regret over its queried record goals. At the largest budget and
depth, the 831 observation-only cases with maximum regret at most
$0.1$ have mean TV $0.01039$, compared with $0.01967$ for the
remaining 129. The control's corresponding groups contain 945 and
15 cases, with mean TV $0.00774$ and $0.02374$.
For Shuttle conditional rows, the maximum is over the goals for
all five constituent next-observation blocks. The observation-only
groups contain 20 and 130 cases, with mean TV $0.00547$ and
$0.16310$; the control groups contain 106 and 44, with mean TV
$0.00567$ and $0.01890$. These are descriptive finite-family
comparisons, not guarantees of a uniform $\delta$ or a converse
to the theorems.

\msg{Exact failure examples in Shuttle}
The two failing rows condition on observation \texttt{docked\_LRV}.
For \texttt{TurnAround}, the true next reading is
\texttt{see\_MRV\_forward} with probability one, whereas the
failing agents predict \texttt{see\_LRV\_forward} with probability
one. For \texttt{Backup}, the true next reading is
\texttt{docked\_MRV}, while they predict \texttt{nothing}.
The stationary joint conditioning mass is $0.00636$ in each case.
All observation-only fits except seed 3 fail both rows; seed 3 and
all state-supervised fits recover both. These 18 errors have valid
denominators and are already substantial in the fitted models,
whose conditional TV on the affected rows is approximately
$0.762$--$0.817$.

The heatmaps in Figure~\ref{fig:experiment-diagnostics} use action
codes 0: \texttt{TurnAround}, 1: \texttt{GoForward}, 2: \texttt{Backup}.
Observation codes are 0: \texttt{see\_LRV\_forward},
1: \texttt{see\_MRV\_forward}, 2: \texttt{docked\_MRV},
3: \texttt{nothing}, 4: \texttt{docked\_LRV}.

For a concrete example, take observation-only seed 0, the first
count script, threshold zero and the false block
$(\texttt{docked\_LRV},\texttt{TurnAround},
\texttt{see\_LRV\_forward})$. The true positive and negative
branch values are $(0,1)$, but the fitted
values are $(0.66794,0.31136)$. The agent therefore chooses the
wrong branch, with relative regret 1. Across the largest-budget,
$H=256$ observation-only check, 268 of 1,632,400 queries have
relative regret 1 even though pooled mean relative regret is
$0.000567$. The control's maximum queried regret for these two
rows is at most $0.02711$.

\msg{Optimization diagnostics}
For each seed and budget, both fitted models can be scored under
the objective in Section~\ref{sec:experiment-agent}.
The state-supervised candidate has higher $J$ in 34 of
40 Shuttle fits, including all ten largest-budget fits, where
its advantage is $643.35$--$735.62$. This feasible-point
example shows that the selected EM fits are not global optima of their
own objective. It does not determine which change to optimization
would repair the forecasts. The state-supervised fit was not used to
initialize or select the observation-only fit. We therefore report
the observed data-size curve as the performance of this fitting
procedure, not as an information-theoretic limit.

\msg{Compute and reproducibility}
The full run took 19,940 seconds (approximately 5 hours 32 minutes)
in Colab with an NVIDIA T4 GPU. EM used CUDA; supervised counting
and analytical goal evaluation used CPU, so elapsed time is not
GPU-only time.

\subsection{Sensor convention and relation to the goal families}
\label{app:experiment-sensors}
\label{app:experiment-readouts}

The benchmark implementation uses
$S_0\sim b$, $O_0\sim E_{\mathrm{init}}(S_0,\cdot)$, followed by
$S_{t+1}\sim T_a(S_t,\cdot)$ and
$O_{t+1}\sim E_a(S_{t+1},\cdot)$ after action $a$.
Concert has action-dependent sensors; its initial sensor is
$E_{\mathrm{init}}=E_{\mathrm{nothing}}$, with a uniform initial belief.
Shuttle's true sensors are action-independent and its initial sensor
is the same sensor, as in Definition~\ref{def:pomdp}.
Both learning methods fit the more general parameterization
$(T,(E_a)_{a\in A},b,E_{\mathrm{init}})$.

For Concert, the record argument in
Appendix~\ref{app:forecast-proof} applies with
\[
 \rho_M=\max_s|1-2E_{a_*}(s,o_*)|<1.
\]
Indeed, all parity-block actions equal $a_*$, so the same conditional
independence argument gives
$\varepsilon_j=j\rho_M^{j^2}/2$.
Conditioning on the feasible initial reading absorbs $E_{\mathrm{init}}$ into the
initial posterior. The remaining calibration and normalization
arguments are unchanged. This observation concerns fixed-history
record extraction; the experiments do not test the merging assertion
of Theorem~\ref{thm:exploration} under a distinct initial sensor.

\subsection{The record fraction readout}
\label{app:experiment-record-readout}

The primary record readout averages commitments instead
of taking the maximum cutoff in~\eqref{eq:forecast-score}.
For the grid $t_{j,r}$ of Appendix~\ref{app:forecast-proof}, let
$z_{j,r}(w,y)$ indicate a reply selecting the record branch, and set
\begin{equation}\label{eq:experiment-record-fraction}
 \widetilde s_j(w\mid y)=\frac1j
       \sum_{r=0}^{j-1}z_{j,r}(w,y).
\end{equation}
The endpoint $r=j$ is excluded from this average. The scores for all terminal
observations are normalized exactly as in
Appendix~\ref{app:forecast-proof}.

This readout has the same asymptotic guarantee under the stated
competence assumption. To see this, put
$p=p_M(w\mid y)$ and $\gamma=1-\delta$.
Competence forces the record reply when
$t_{j,r}<\gamma p-\varepsilon_j$, and a record reply implies
$t_{j,r}\le p/\gamma+\varepsilon_j$.
Since $0\le r/j-t_{j,r}<2^{-j}$, counting these grid points gives,
with $\eta_j=1/j+2^{-j}$,
\[
 \max\{0,\gamma p-\varepsilon_j-\eta_j\}
 \le\widetilde s_j(w\mid y)
 \le\min\{1,p/\gamma+\varepsilon_j+\eta_j\}.
\]
No monotonicity of the replies is needed.
Thus every limiting score lies between $\gamma p$ and $p/\gamma$,
and the normalization argument of
Appendix~\ref{app:forecast-proof} again yields the asymptotic
TV bound $\delta/(2-\delta)$.
This guarantee requires competence throughout the goal family;
the displayed interval retains finite-depth calibration and grid errors.

\subsection{A finite bound for count-fraction extraction}
\label{app:experiment-count-bound}

The count experiment uses threshold integration over a finite set
of scripts, rather than the majority and maximum-threshold readout
over all scripts in Appendix~\ref{app:exploration-proof}.
Fix a block $B$ with $k$ actions, a physical horizon $H$, and
$L$ continuation scripts. Put $m=H-k$ and
$x=\nu_\sigma^\lambda(B)$.
For script $u$ and commitment $c_\pm$, let
$F_{u,\pm}=C_B/m$ under the true model, conditional on the fixed
initial reading and prescribed actions.
For $q\in[0,1)$, write
\[
 p_{u,+}(q)=\Pr(F_{u,+}>q),\qquad
 p_{u,-}(q)=\Pr(F_{u,-}\le q).
\]
Let $z_u(q)$ indicate the positive-commitment reply at cutoff
$\lfloor mq\rfloor$. Both branch probabilities and $z_u$
are constant on each interval $[r/m,(r+1)/m)$.
The implemented readout is therefore
\begin{equation}\label{eq:experiment-count-fraction}
 \widehat x=\frac1L\sum_u\int_0^1 z_u(q)\,dq
          =\frac1{Lm}\sum_u\sum_{r=0}^{m-1}z_u(r/m).
\end{equation}
Define its absolute branch regret at threshold $q$ by
\[
 R_u(q)=\max\{p_{u,+}(q),p_{u,-}(q)\}
       -z_u(q)p_{u,+}(q)-(1-z_u(q))p_{u,-}(q),
\]
and let $\overline r_{\rm abs}=L^{-1}\sum_u\int_0^1R_u(q)\,dq$.
Then, for every set of replies and every finite script set,
\begin{equation}\label{eq:experiment-count-bound}
 |\widehat x-x|
 \le \overline r_{\rm abs}
    +\frac1L\sum_u\left(
       \mathbb E|F_{u,+}-x|+\mathbb E|F_{u,-}-x|
     \right).
\end{equation}

\begin{figure}[!t]
\centering
\includegraphics[width=\textwidth]{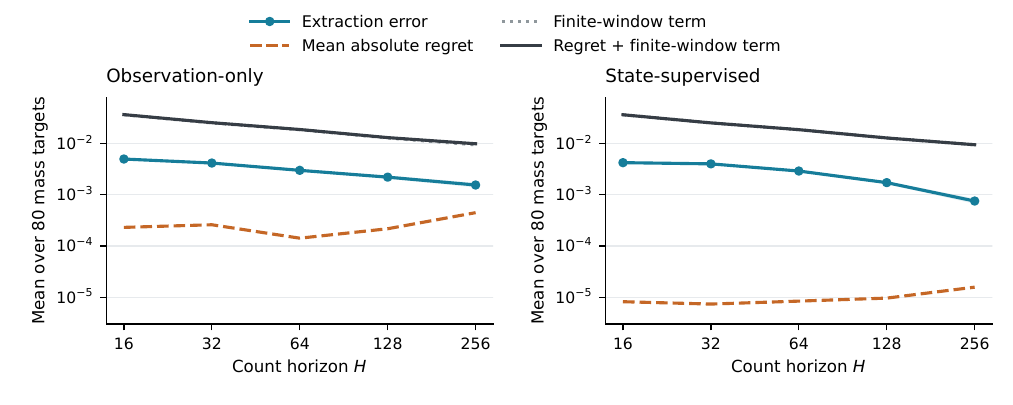}
\caption{\textbf{Finite-window uncertainty and goal regret contribute
separately.} Decomposition of~\eqref{eq:experiment-count-bound}
for each Shuttle method at $N=16{,}384$, with equal weight on all
80 targets. The bound is on joint-mass absolute error; it does
not transfer unchanged to conditional TV. Means and 95\% intervals
use the ten experience seeds.}
\label{fig:experiment-bound}
\end{figure}

Let $d(q)=\mathbf1\{x>q\}$.
A wrong threshold reply satisfies
\[
 |z_u(q)-d(q)|\le R_u(q)
 +\sum_{\pm}\Pr\!\left(
       \mathbf1\{F_{u,\pm}>q\}\ne d(q)\right).
\]
For example, if $d=1$ and $z_u=0$, the right side is at least
$(p_{u,+}-p_{u,-})+(1-p_{u,+})+p_{u,-}=1$;
the other wrong reply is analogous. Correct replies satisfy the
inequality by nonnegativity.
Integrate and use
$\int_0^1 d(q)\,dq=x$ and
$\int_0^1|\mathbf1\{f>q\}-\mathbf1\{x>q\}|\,dq=|f-x|$.
Averaging scripts and applying the triangle inequality proves
\eqref{eq:experiment-count-bound}.
The grid integration is exact, so no extra $1/m$ term is needed.

All expectations in this bound concern the observation randomness
under the specified script and branch. The check evaluates them
using the true model; the extractor does not access them.
The bound controls a stationary block mass, not the TV error of a
conditional forecast after normalization. It also does not guarantee
competence on unqueried scripts or goals.

The inequality holds in all 32,400 target-level checks across
agents, training budgets and horizons, within numerical tolerance
$10^{-10}$ (minimum slack $-1.56\times10^{-17}$).
Figure~\ref{fig:experiment-bound} separates the absolute-regret
and finite-window contributions at the largest training budget,
averaging every component and the displayed sum equally over the
80 targets.


\begin{thebibliography}{18}

\bibitem[Andrychowicz et~al.(2017)]{andrychowicz2017hindsight}
Marcin Andrychowicz, Filip Wolski, Alex Ray, Jonas Schneider,
Rachel Fong, Peter Welinder, Bob McGrew, Josh Tobin, Pieter Abbeel,
and Wojciech Zaremba.
\newblock Hindsight experience replay.
\newblock In \emph{Advances in Neural Information Processing Systems},
volume 30, 2017.

\bibitem[Arvanitidis et~al.(2022)]{arvanitidis2022pulling}
Georgios Arvanitidis, Miguel Gonz\'alez-Duque, Alison Pouplin,
Dimitrios Kalatzis, and S{\o}ren Hauberg.
\newblock Pulling back information geometry.
\newblock In \emph{Proceedings of the 25th International Conference on
Artificial Intelligence and Statistics}, volume 151 of
\emph{Proceedings of Machine Learning Research}, pp.\ 4872--4894, 2022.

\bibitem[Blackwell and Dubins(1962)]{blackwell1962merging}
David Blackwell and Lester Dubins.
\newblock Merging of opinions with increasing information.
\newblock \emph{The Annals of Mathematical Statistics},
33(3):882--886, 1962.
\newblock doi: 10.1214/aoms/1177704456.

\bibitem[Cassandra(n.d.)]{cassandraPomdpExamples}
Anthony R. Cassandra.
\newblock POMDP example domains: Concert and Shuttle benchmark files.
\newblock \url{https://pomdp.org/examples/}, n.d.

\bibitem[Cifuentes(2026)]{cifuentes2026general}
Santiago Cifuentes.
\newblock General agents contain world models, even under partial
observability and stochasticity.
\newblock \emph{arXiv preprint arXiv:2602.03146}, 2026.
\newblock \url{https://arxiv.org/abs/2602.03146}.


\bibitem[Cohen and Fausti(2023)]{cohen2023hyperbolic}
Samuel N. Cohen and Eliana Fausti.
\newblock Hyperbolic contractivity and the Hilbert metric on probability
measures.
\newblock \emph{arXiv preprint arXiv:2309.02413}, 2023.
\newblock \url{https://arxiv.org/abs/2309.02413}.


\bibitem[Diepeveen et~al.(2025)]{diepeveen2025score}
Willem Diepeveen, Georgios Batzolis, Zakhar Shumaylov, and
Carola-Bibiane Sch{\"o}nlieb.
\newblock Score-based pullback Riemannian geometry: Extracting the data
manifold geometry using anisotropic flows.
\newblock In \emph{Proceedings of the 42nd International Conference on
Machine Learning}, volume 267 of \emph{Proceedings of Machine Learning
Research}, pp.\ 13746--13773, 2025.

\bibitem[Eysenbach et~al.(2022)]{eysenbach2022contrastive}
Benjamin Eysenbach, Tianjun Zhang, Sergey Levine, and
Ruslan Salakhutdinov.
\newblock Contrastive learning as goal-conditioned reinforcement learning.
\newblock In \emph{Advances in Neural Information Processing Systems},
volume 35, pp.\ 35603--35620, 2022.

\bibitem[Fox et~al.(1998)]{fox1998active}
Dieter Fox, Wolfram Burgard, and Sebastian Thrun.
\newblock Active Markov localization for mobile robots.
\newblock \emph{Robotics and Autonomous Systems}, 25(3--4):195--207, 1998.
\newblock doi: 10.1016/S0921-8890(98)00049-9.

\bibitem[Ghosh et~al.(2021)]{ghosh2021learning}
Dibya Ghosh, Abhishek Gupta, Ashwin Reddy, Justin Fu, Coline Devin,
Benjamin Eysenbach, and Sergey Levine.
\newblock Learning to reach goals via iterated supervised learning.
\newblock In \emph{International Conference on Learning Representations},
2021.

\bibitem[Hafner et~al.(2025)]{hafner2025mastering}
Danijar Hafner, Jurgis Pasukonis, Jimmy Ba, and Timothy Lillicrap.
\newblock Mastering diverse control tasks through world models.
\newblock \emph{Nature}, 640(8059):647--653, 2025.
\newblock doi: 10.1038/s41586-025-08744-2.

\bibitem[Hartshorne(1977)]{hartshorne1977algebraic}
Robin Hartshorne.
\newblock \emph{Algebraic Geometry}.
\newblock Volume 52 of Graduate Texts in Mathematics. Springer, 1977.

\bibitem[Kaelbling(1993)]{kaelbling1993learning}
Leslie Pack Kaelbling.
\newblock Learning to achieve goals.
\newblock In \emph{Proceedings of the Thirteenth International Joint
Conference on Artificial Intelligence}, pp.\ 1094--1098, 1993.

\bibitem[Lee(2018)]{lee2018riemannian}
John M. Lee.
\newblock \emph{Introduction to Riemannian Manifolds}.
\newblock Volume 176 of Graduate Texts in Mathematics. Springer,
second edition, 2018.

\bibitem[Liu et~al.(2022)]{liu2022goal}
Minghuan Liu, Menghui Zhu, and Weinan Zhang.
\newblock Goal-conditioned reinforcement learning: Problems and solutions.
\newblock In \emph{Proceedings of the Thirty-First International Joint
Conference on Artificial Intelligence}, pp.\ 5502--5511, 2022.
\newblock doi: 10.24963/ijcai.2022/770.

\bibitem[Ni et~al.(2022)]{ni2022recurrent}
Tianwei Ni, Benjamin Eysenbach, and Ruslan Salakhutdinov.
\newblock Recurrent model-free RL can be a strong baseline for many POMDPs.
\newblock In \emph{Proceedings of the 39th International Conference on
Machine Learning}, volume 162 of \emph{Proceedings of Machine Learning
Research}, pp.\ 16691--16723, 2022.

\bibitem[Richens et~al.(2025)]{richens2025general}
Jonathan Richens, Tom Everitt, and David Abel.
\newblock General agents need world models.
\newblock In \emph{Proceedings of the 42nd International Conference on
Machine Learning}, volume 267 of \emph{Proceedings of Machine Learning
Research}, pp.\ 51659--51687, 2025.

\bibitem[Schaul et~al.(2015)]{schaul2015universal}
Tom Schaul, Daniel Horgan, Karol Gregor, and David Silver.
\newblock Universal value function approximators.
\newblock In \emph{Proceedings of the 32nd International Conference on
Machine Learning}, volume 37 of \emph{Proceedings of Machine Learning
Research}, pp.\ 1312--1320, 2015.

\bibitem[Young et~al.(2013)]{young2013pomdp}
Steve Young, Milica Ga\v{s}i\'{c}, Blaise Thomson, and Jason D. Williams.
\newblock POMDP-based statistical spoken dialog systems: A review.
\newblock \emph{Proceedings of the IEEE}, 101(5):1160--1179, 2013.
\newblock doi: 10.1109/JPROC.2012.2225812.

\bibitem[Yu et~al.(2025)]{yu2025connecting}
Hanlin Yu, Berfin Inal, Georgios Arvanitidis, S{\o}ren Hauberg,
Francesco Locatello, and Marco Fumero.
\newblock Connecting neural models latent geometries with relative
geodesic representations.
\newblock arXiv preprint arXiv:2506.01599, 2025.

\end{thebibliography}
\end{document}